\documentclass[preprint,3p,11pt,numbers]{elsarticle}
\usepackage[british]{babel}
\usepackage{amsmath,amssymb}
\usepackage{graphicx}
\let\origincludegraphics\includegraphics
\renewcommand{\includegraphics}[2][]{{\setlength{\fboxsep}{0pt}\setlength{\fboxrule}{0.4pt}\fbox{\origincludegraphics[#1]{#2}}}}
\usepackage{subcaption}
\usepackage{tikz}
\usepackage{float}
\usetikzlibrary{positioning,arrows.meta}
\usepackage{booktabs}
\usepackage{array}
\usepackage{tabularx}
\usepackage{xcolor}
\usepackage{algorithm}
\usepackage{algpseudocode}
\algrenewcommand\algorithmicrequire{\textbf{Input:}}
\algrenewcommand\algorithmicensure{\textbf{Output:}}
\newcounter{guideq}
\usepackage{textcomp}
\usepackage{xurl}
\PassOptionsToPackage{hyphens}{url}
\usepackage[hidelinks]{hyperref}



\journal{Engineering Applications of Artificial Intelligence}

\begin{document}
\hypersetup{pdfauthor={Lighton Phiri, Peter Daka, Lloyd Hangoma, Harris Shikapande, David Tembo},pdftitle={Towards Low-Cost Artificial Intelligence-Driven Road Condition Monitoring: Pothole Mapping from Consumer Dashcam Video in Zambia}}
\begin{frontmatter}

\title{Towards Low-Cost Artificial Intelligence-Driven Road Condition Monitoring: Pothole Mapping from Consumer Dashcam Video in Zambia}

\author[dci,datalab]{Lighton~Phiri\corref{cor1}}
\cortext[cor1]{Corresponding author}
\ead{lighton.phiri@unza.ac.zm}
\author[datalab,lis]{Peter~Daka\fnref{eq}}
\author[datalab,lis]{Lloyd~Hangoma\fnref{eq}}
\author[dci,datalab,lis]{Harris~Shikapande\fnref{eq}}
\author[datalab,lis]{David~Tembo\fnref{eq}}
\fntext[eq]{These authors contributed equally to this work.}

\affiliation[dci]{organization={Department of Computing and Informatics, University of Zambia},
            city={Lusaka},
            country={Zambia}}
\affiliation[datalab]{organization={DataLab Research Group, University of Zambia},
            city={Lusaka},
            country={Zambia}}
\affiliation[lis]{organization={Department of Library and Information Science, University of Zambia},
            city={Lusaka},
            country={Zambia}}

\begin{abstract}
Road agencies in low-income countries typically find potholes by driving and looking. This paper contributes an artificial intelligence pipeline that turns footage from a consumer dashcam into a geolocated pothole inventory, and applies it to the engineering problem of road maintenance in Zambia, with requirements drawn from interviews with two road authorities. The contributions to artificial intelligence are: recovery of the vehicle's position from text burned into the video; calibration of the camera from its own footage, so that potholes are positioned and repeated sightings merged; and an evaluation, with an openly released test set, of how object detectors transfer to Zambian roads. On 294 hand-transcribed overlays, 94 to 98\% of fields were read correctly. On 1,124 test frames, the best published pothole detector reached a mean average precision of 0.024, a general text-prompted detector 0.046, and a detection transformer fine-tuned on public and 596 local images 0.057; none is accurate enough for unsupervised use. Merging by vehicle position within 15~m counted 64 potholes for 191; positioning potholes from their boxes counted 206. In the application, 161.81~hours of footage were processed on one laptop, faster than real time. An author judged 900 random detections from the published map: 23\% showed road damage. A filter trained on such judgements hid 85\% of the clearly false detections and 1\% of those showing damage. Low-cost hardware is therefore sufficient for processing and publication, whereas detection still requires local labels and human checking.
\end{abstract}

\begin{keyword}
Pothole detection \sep Object detection \sep Domain shift \sep Optical character recognition \sep Camera calibration \sep Dashcam \sep Road maintenance
\end{keyword}
\end{frontmatter}

\section{Introduction}\label{sec:introduction}
Road condition monitoring is the routine collection of data on the state of a road surface in order to plan and prioritise maintenance. Potholes---bowl-shaped losses of surface material with broken edges---are the defect that road users notice most, and the one most often reported to road authorities. Surveys of pothole detection methods distinguish manual visual inspection, which remains the most widely used approach, from vibration-based sensing and from two- and three-dimensional vision-based methods \citep{ma2022computer,safyari2024review}. Vision-based detection from vehicle-mounted cameras is generally regarded as the most cost-effective of the automated approaches, and public benchmarks such as the Road Damage Dataset \citep{arya2024rdd2022} have made deep learning detectors for road damage widely available.

\begin{figure}[!htbp]
\centering
\begin{subfigure}[b]{0.493\textwidth}\centering\includegraphics[width=\linewidth]{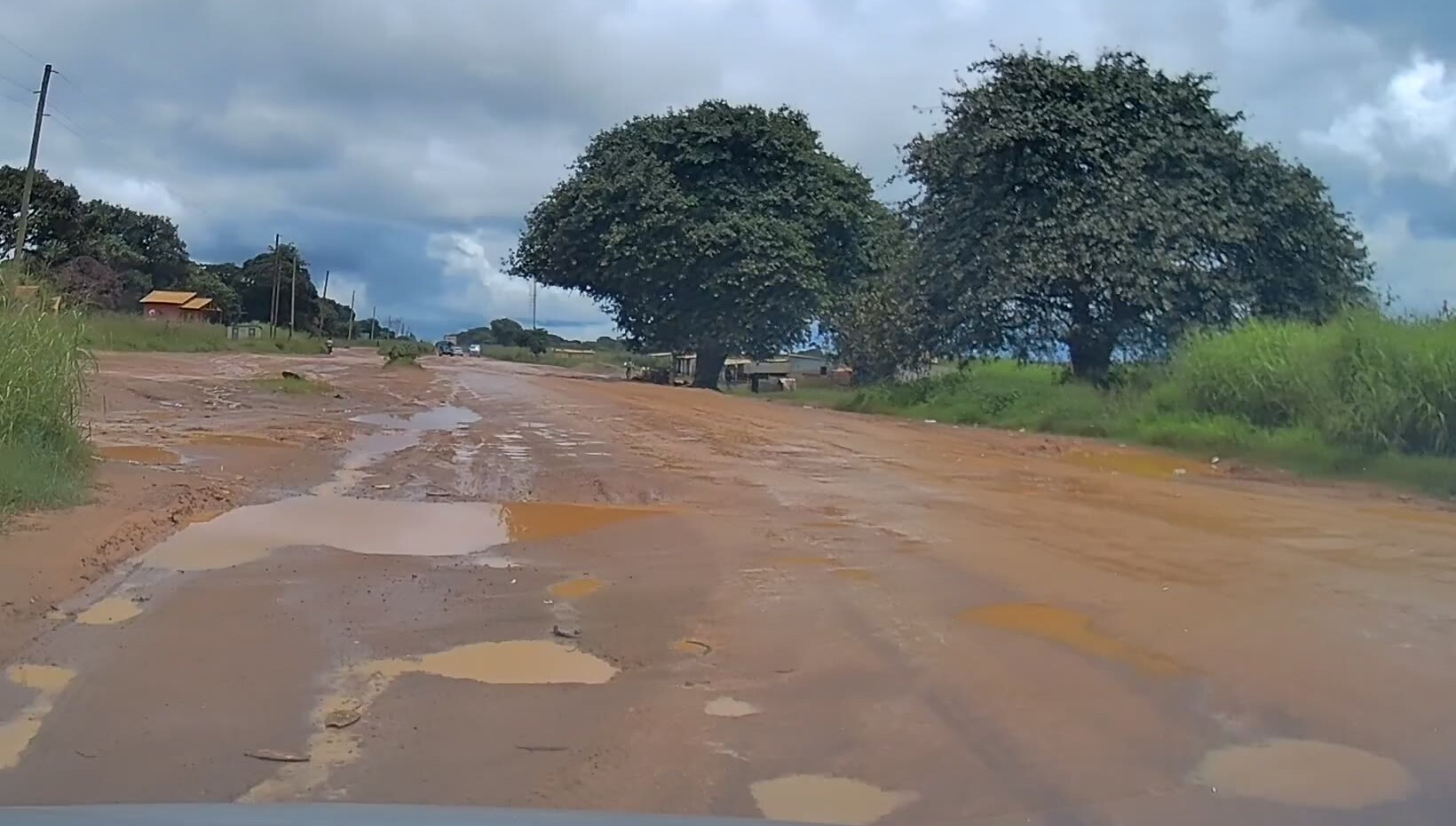}\caption{}\end{subfigure}\hfill
\begin{subfigure}[b]{0.493\textwidth}\centering\includegraphics[width=\linewidth]{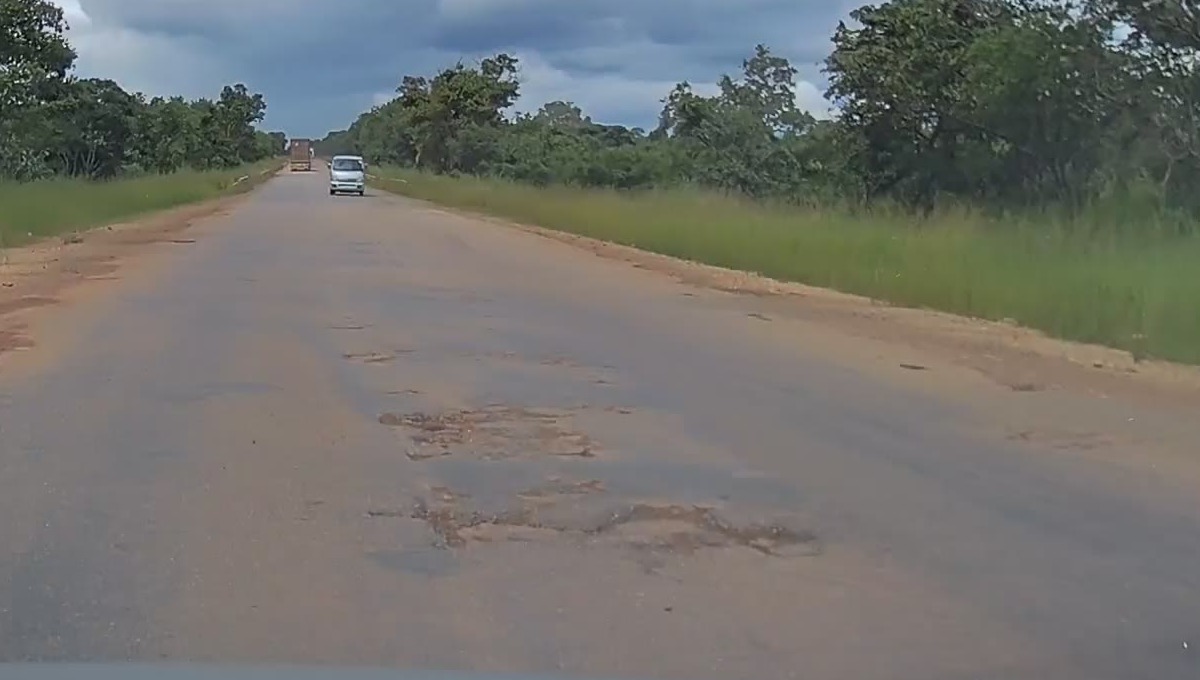}\caption{}\end{subfigure}
\caption{Potholes on roads driven between Mkushi and Chinsali, Zambia, on February 10, 2026: (a)~water-filled potholes across the width of the road, Serenje District, Central Province; (b)~broken surfacing on a paved road, Mpika District, Muchinga Province. The images are cropped from the dashcam footage used in this study, and were chosen to illustrate the severity of the problem rather than the typical condition of the roads.}
\label{fig:severity}
\end{figure}

The Republic of Zambia provides a classic case example for this problem. The Road Development Agency (RDA) is responsible for a classified network of about 67,671~km, of which 40,454~km is designated as the Core Road Network \citep{rda2024annual}; Section~\ref{sec:roads} sets out how these roads are classified and which authorities are responsible for them. The problem is severe: in an in-house survey of selected roads in 2024, the RDA rated 53\% of main roads as poor and 70\% of district roads as very poor \citep{rda2024annual}. The footage used in this study illustrates how severe the damage can be. On a single drive from Mkushi to Chinsali in February 2026, water-filled potholes extended across the full width of the road in Serenje District, where the recording vehicle was moving at only 6~km/h (Figure~\ref{fig:severity}(a)), and the surfacing of a paved road in Mpika District had broken up in several places (Figure~\ref{fig:severity}(b)). The means available for finding and recording such defects are, however, limited. Semi-structured interviews conducted for this study in August 2024 established that the RDA carries out road surface surveys with two instrumented survey vehicles, stationed in Lusaka, for the whole country; the vehicles capture pavement images, but defects are flagged by hand by two technicians on board, and the location and size of each pothole are only determined in post-survey analysis. The Lusaka City Council (LCC), responsible for the capital's urban roads, relies on visual inspections carried out about once a week, recorded in site record books and on an engineer's laptop, and limited by the availability of vehicles and fuel. Neither authority has an interactive map of road defects. In addition, the authors' earlier capstone project \citep{daka2024pothole} demonstrated a prototype that classified dashcam frames as containing a pothole or not, but did not evaluate detection, positional accuracy or the counting of unique potholes. Both the prototype and the present study are part of the Road Safety in Zambia Project \citep{datalab2026roadsafety}, initiated by the DataLab Research Group at the University of Zambia in 2024, which focuses on technological interventions to improve road safety in Zambia.

The motivation for this work is three-fold:
\begin{enumerate}
    \item Road authorities in under-resourced settings cannot afford to scale up instrumented survey vehicles, while low-cost consumer dashcams can easily be fitted to ordinary vehicles, including those that the authorities already use for inspections.
    \item Many consumer dashcams with a Global Positioning System (GPS) receiver can burn the vehicle's position, speed and time into the video, but they rarely expose the underlying telemetry---the same readings stored as data---in a documented form; recovering positions from the video itself would remove the need for additional equipment.
    \item Publicly available pothole detectors are trained mostly on roads in Asia, Europe and North America, and there is little published evidence on how well they transfer to the paved and gravel roads of Southern Africa.
\end{enumerate}

This paper presents a study conducted at the University of Zambia to investigate whether footage from a consumer dashcam can be turned into a pothole inventory that is useful to road agencies. The study comprised of three phases. First, requirements were elicited through interviews with the RDA and the LCC and analysed thematically. Secondly, an end-to-end pipeline was implemented that turns dashcam clips into a geolocated pothole inventory on a commodity computer and publishes it on a public web map, the Road Condition Monitor. Finally, the pipeline was evaluated on a corpus of footage recorded across seven of Zambia's ten provinces, using video-derived ground truth.

Specifically, the study was guided by the following specific objectives:
\begin{itemize}
    \item To identify the requirements of Zambian road authorities for an automated pothole inventory.
    \item To determine how accurately vehicle positions can be recovered from the text burned into consumer dashcam video.
    \item To evaluate how publicly available pothole detectors transfer to Zambian dashcam footage, before and after fine-tuning.
    \item To determine how well repeated detections can be merged into unique potholes.
    \item To estimate the coverage, throughput and cost of the pipeline at network scale, relative to current practice.
\end{itemize}

The corresponding research questions were as follows:
\begin{itemize}
    \item[RQ1] What do Zambia's road authorities require of an automated pothole inventory?
    \item[RQ2] How accurately can the position and time of each frame be recovered from the burned-in overlay of a consumer dashcam, without access to its telemetry?
    \item[RQ3] How well do publicly available pothole detectors perform on Zambian dashcam footage, and to what extent does fine-tuning on public road-damage images and a small local pool improve them?
    \item[RQ4] How accurately does the merging of repeated detections recover the number of unique potholes on a stretch of road?
    \item[RQ5] What coverage, throughput and cost does the pipeline achieve on a commodity computer, compared with manual inspection and instrumented survey vehicles?
\end{itemize}

The main contributions of this work are as follows:
\begin{itemize}
    \item Requirements for automated pothole inventories, derived from interviews with the two authorities responsible for the roads of Zambia's capital city.
    \item A method for recovering vehicle positions from burned-in dashcam overlays, combining optical character recognition (OCR) with an error-correcting parser and spatio-temporal consistency filters, and an evaluation of its accuracy against hand-transcribed overlays.
    \item A calibration of the camera from the speed burned into its own footage, with which each pothole is positioned from its box, and an evaluation against track-level video annotation of how repeated detections are associated into unique potholes.
    \item A cross-domain evaluation of publicly available pothole detectors on Zambian roads, zero-shot (as published, without further training) and after fine-tuning, together with a text-prompted detector, a detection transformer and a learning curve over the local training frames.
    \item An anonymised Zambian dashcam pothole evaluation set, with its datasheet, and the open-source code of the pipeline and of the deployed Road Condition Monitor.
    \item An estimate, from 900 detections judged by a person, of how much of what the published map shows is road damage, and a small filter, trained on such judgements, that hides false detections.
\end{itemize}

The remainder of this paper is organised as follows: Section~\ref{sec:related} discusses related work; Section~\ref{sec:methodology} outlines the methodology: the research design, the elicitation of requirements, the development of the pipeline and the Road Condition Monitor, and their evaluation; Section~\ref{sec:results} presents the results; Section~\ref{sec:discussion} discusses the findings and threats to validity; and, finally, Section~\ref{sec:conclusion} provides concluding remarks.

\section{Background and Related Work}\label{sec:related}
\subsection{Roads and Road Authorities in Zambia}\label{sec:roads}
Responsibility for a pothole in Zambia depends on the class of the road on which it lies. The Roads and Road Traffic Act of 1958 (Chapter~464 of the Laws of Zambia) provided for the care, maintenance and construction of roads and divided public roads into six classes: inter-territorial main roads, territorial main roads, district roads, branch roads, rural roads and estate roads (section~3) \citep{zambia1958roads}. Under that Act, each class had a highway authority: the Director of Roads for main roads outside local authority areas, the local authority (a municipal council, township council or mine township board) for main and district roads within its area, an authority appointed by the Minister for district and branch roads outside such areas, and the rural council for rural roads (sections~4 to~7 and~12). Each highway authority was required to construct, care for and maintain the roads within its jurisdiction and to bear the costs of doing so (section~31).

Parts~I to~IV of that Act, including the classification and the highway authorities, were repealed by section~79 of the Public Roads Act No.~12 of 2002, which came into force on January 30, 2004 and was amended in 2006 and 2022 \citep{zambia2002publicroads}. The Public Roads Act established the RDA (section~3) to plan, manage and co-ordinate the road network, carry out routine and emergency maintenance and advise other road authorities (section~4), and vested all designated public roads in the President as public land (section~9). It groups public roads into three tiers (section~9): primary roads, comprising inter-territorial main roads, listed in its Third Schedule, and territorial main roads; secondary roads, namely district roads; and tertiary roads, comprising branch, urban, rural, estate and park roads. The Director of the RDA is the road authority for inter-territorial and territorial main roads, including within local authority areas (section~10); the local authority is the road authority for urban roads within its area, and the district council for rural roads, both subject to the RDA's direction (sections~13 and~14); and the road authorities for district, branch, estate and park roads are appointed by the Minister or by the RDA (sections~11, 12, 15 and~16). Where a road authority fails to maintain a road, the RDA may, after notice, carry out the work itself (section~39). The works on all classes are paid for from the National Road Fund.

In its reporting, the RDA divides the 67,671~km gazetted network into a Core Road Network of 40,454~km, made up of trunk (3,116~km), main (3,701~km), district (13,707~km), urban (5,597~km) and primary feeder roads (14,333~km), and a non-core network of 27,217~km of secondary and tertiary feeder, national park, community and other roads; the management of some roads is delegated to local road authorities and to the Department of National Parks and Wildlife \citep{rda2024annual}. The classes are visible to drivers: guidance signs in the Zambian Highway Code number routes with T, M and D prefixes (for example, T2 to Kabwe, M12 to Chipata and D104 to Mfuwe) \citep{mtc2019highwaycode}. Potholes appear in the Highway Code only as a hazard to which road users must adapt, by looking out for them when cycling (rule~83) and driving so as not to splash others from puddles and potholes (rule~186); it describes no channel through which a road user might report one.

The condition of the network is poor, as the RDA's ratings of main and district roads show (Section~\ref{sec:introduction}). In 2024, the RDA allocated 1.035~billion Zambian kwacha (ZMW) to routine and periodic maintenance of roads and bridges, lists pothole patching among its routine maintenance activities, and had 79 routine maintenance contracts under way, covering 1,920.50~km \citep{rda2024annual}. The draft Road Sector Annual Work Plan for 2024 budgets road condition surveys of the trunk, main, district, primary feeder and urban roads as separate line items, alongside routine maintenance of the trunk, main and district roads in all ten regions \citep{rda2024rsawp}. Condition data on the network are therefore gathered through periodic, separately funded surveys, while the road authorities responsible for patching potholes are spread across the RDA, local authorities and other appointed bodies.

\subsection{Road Condition Monitoring in Practice}
\begin{figure}[!tbp]
\centering
\begin{subfigure}[b]{0.624\textwidth}\centering\includegraphics[width=\linewidth]{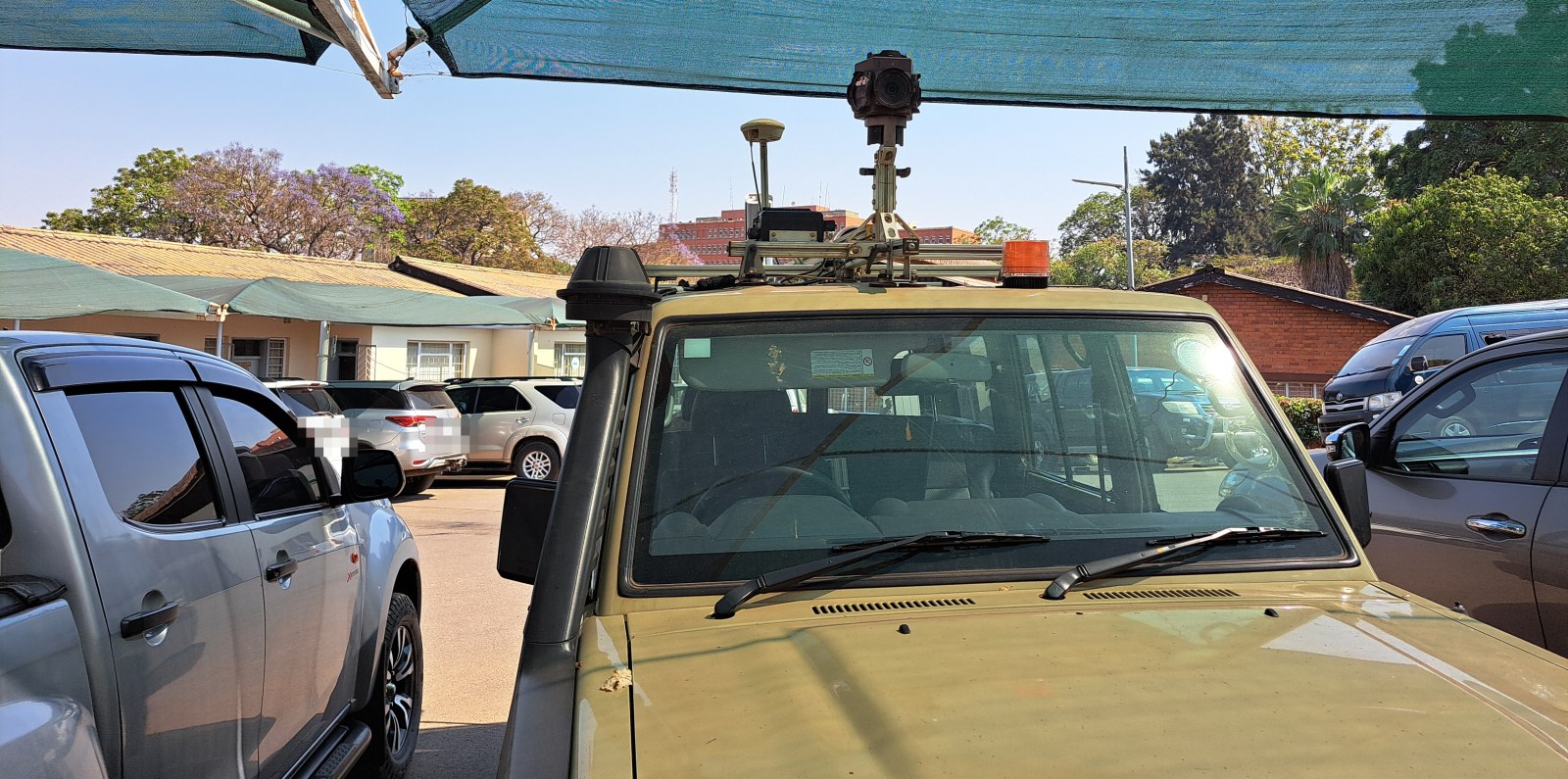}\caption{}\end{subfigure}\hfill
\begin{subfigure}[b]{0.346\textwidth}\centering\includegraphics[width=\linewidth]{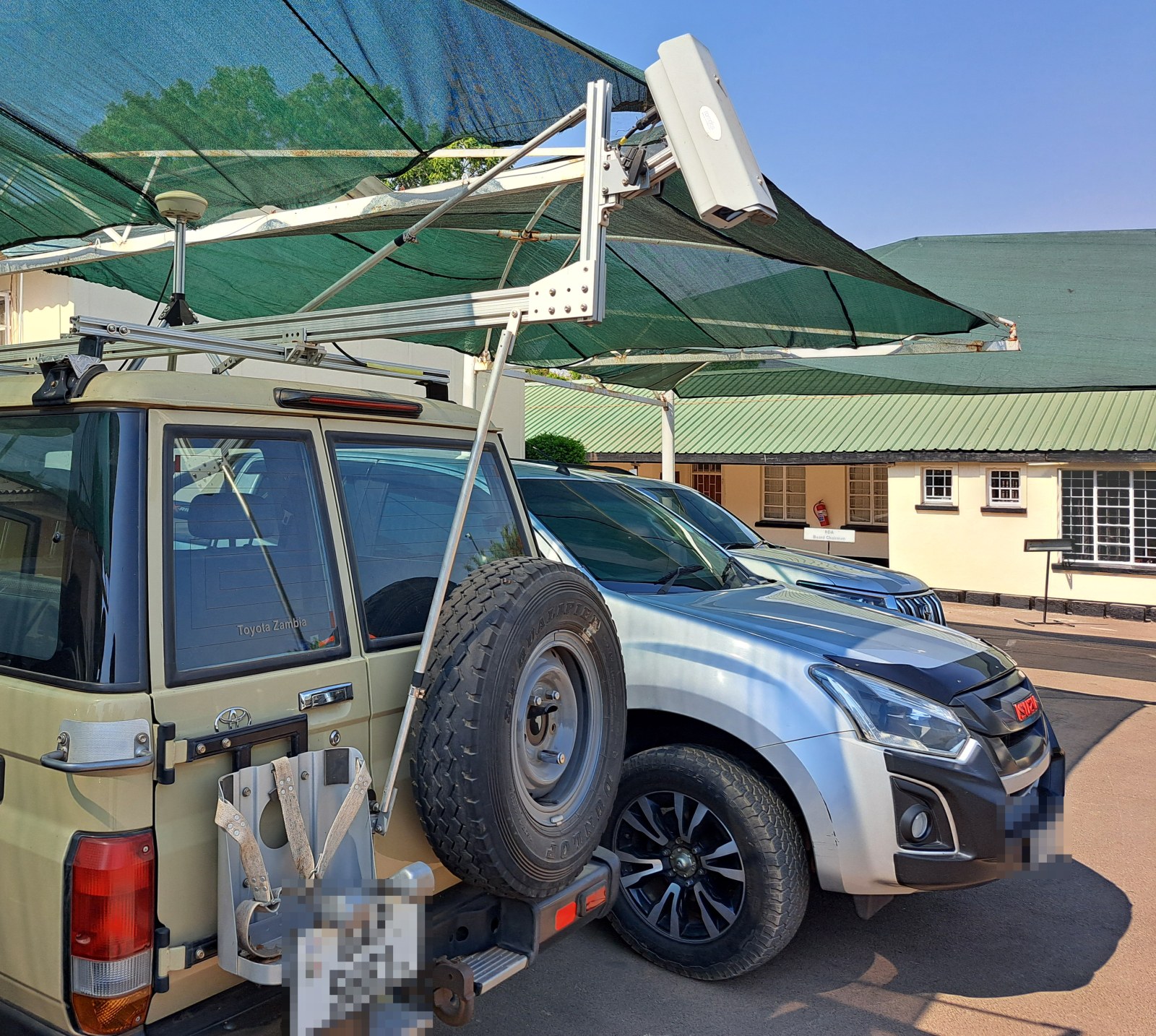}\caption{}\end{subfigure}\\[4pt]
\begin{subfigure}[b]{0.433\textwidth}\centering\includegraphics[width=\linewidth]{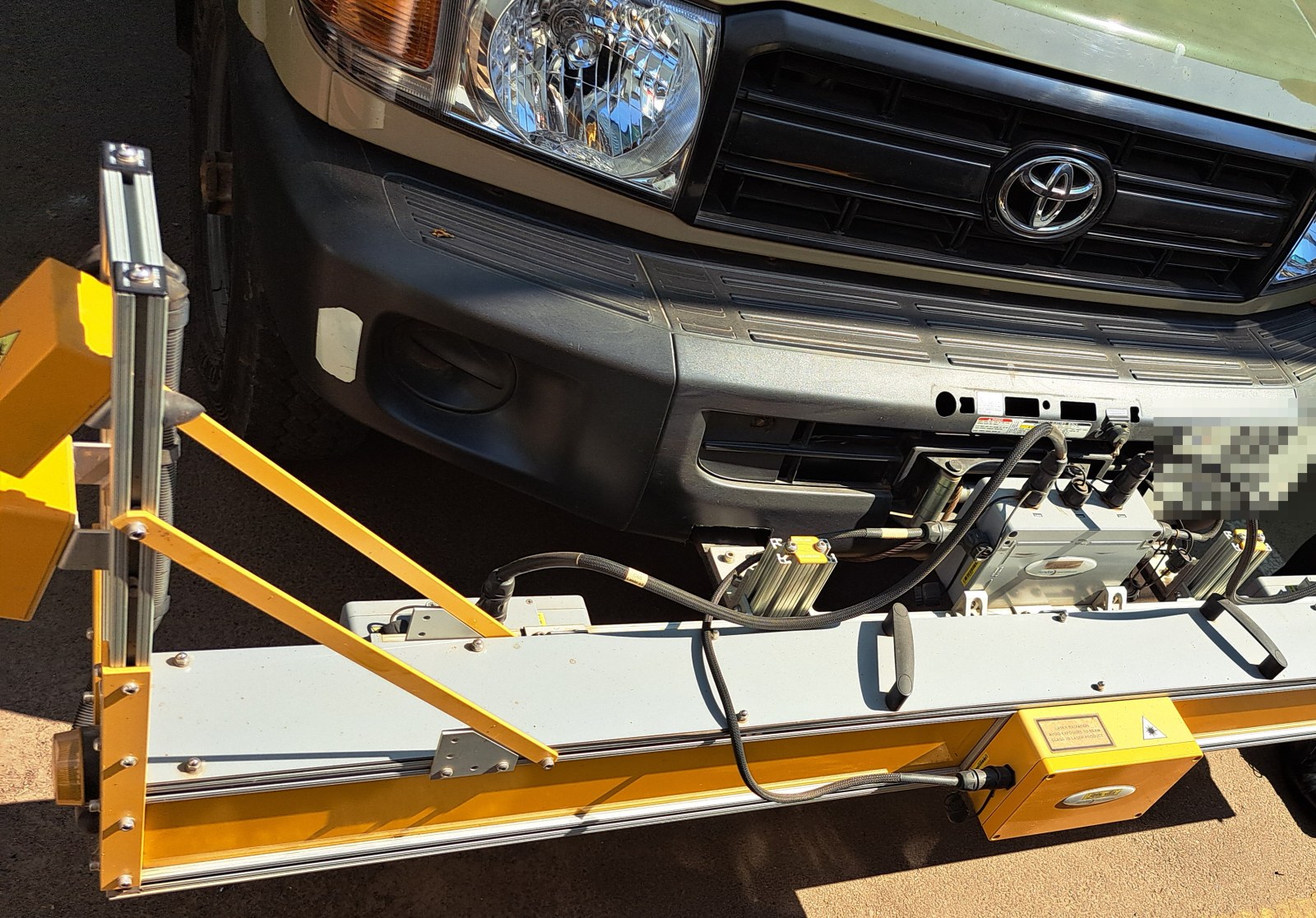}\caption{}\end{subfigure}\hfill
\begin{subfigure}[b]{0.537\textwidth}\centering\includegraphics[width=\linewidth]{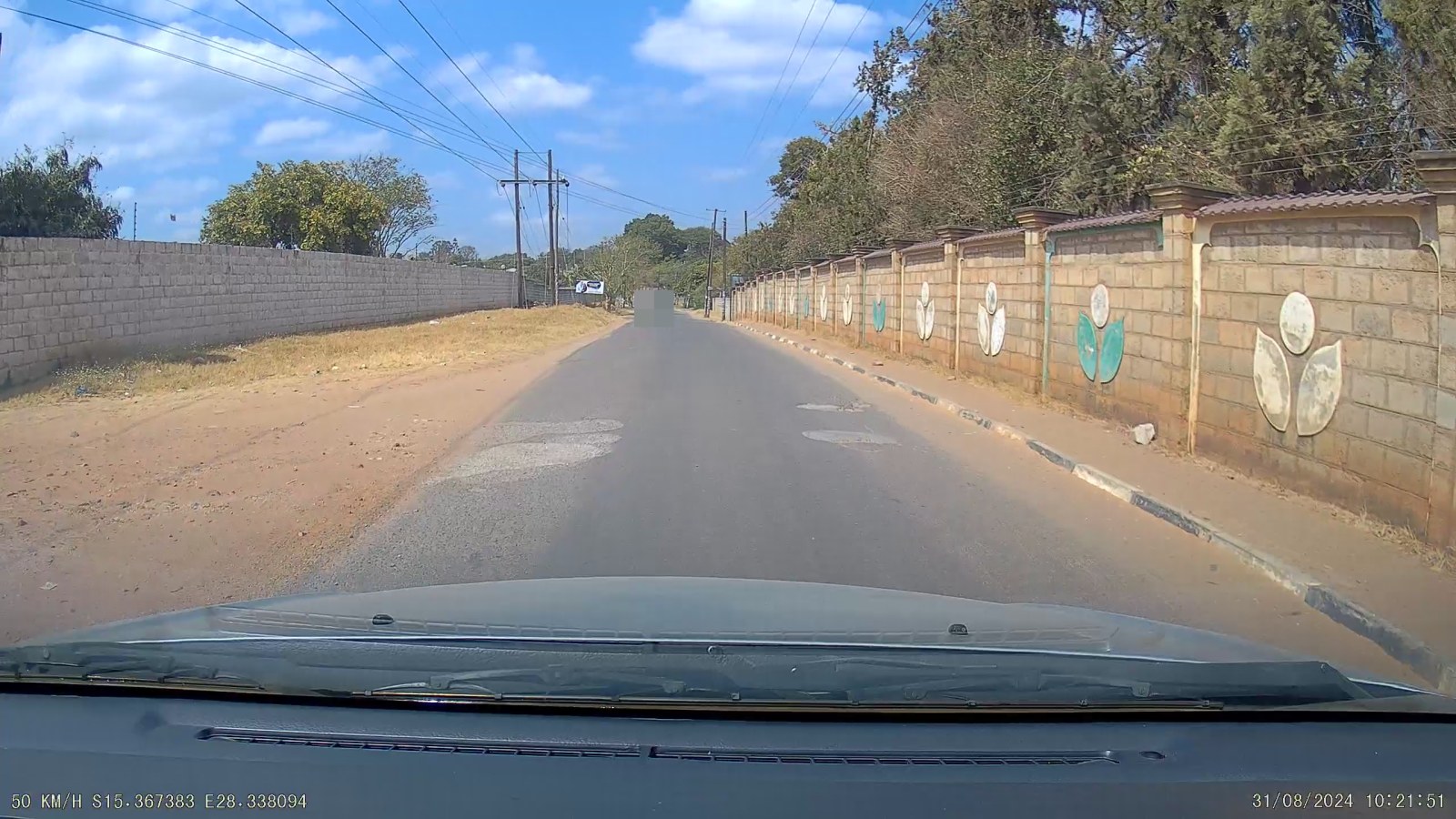}\caption{}\end{subfigure}
\caption{An instrumented survey vehicle of the Road Development Agency compared with a consumer dashcam. (a)~Front of the vehicle, a Toyota Land Cruiser 70-series fitted with survey equipment of the Road Measurement Data Acquisition System (ROMDAS) \citep{romdas2026}, with a roof-mounted 360-degree camera, a global navigation satellite system (GNSS) antenna and a beacon; (b)~rear, with a pavement camera on a boom; (c)~the laser profiler bar mounted at the front to measure roughness; (d)~a frame from the windscreen-mounted consumer dashcam used in this study (Lusaka, August 31, 2024), with speed, position, date and time burned in. Photographs (a) to (c) were taken by the authors at the RDA headquarters, Lusaka, on August 29, 2024; number plates are blurred and bystanders cropped out.}
\label{fig:rdavehicle}
\end{figure}

Road agencies generally combine routine visual inspections with periodic network-level surveys. \citet{safyari2024review} note that manual visual inspection by engineers and certified inspectors remains the most commonly used method for detecting potholes, despite being slow and subjective. Network-level surveys rely on instrumented vehicles that carry laser profilers, pavement cameras and positioning systems; the RDA's two survey vehicles, described in Section~\ref{sec:res-requirements}, are of this kind (Figure~\ref{fig:rdavehicle}). During the visit to the RDA described in Section~\ref{sec:req-method}, its survey database was seen to log the vehicle's position every 5~m of chainage (distance along the road), together with speed and roughness. \citet{eriksson2008pothole} demonstrated an early low-cost alternative, the Pothole Patrol, in which accelerometers and GPS receivers fitted to taxis detected potholes from vibration. \citet{workman2018appropriate} reports trials in five countries of cost-effective approaches to road network and condition analysis for low-volume rural roads, with a focus on high-resolution satellite imagery, and concludes that such approaches suit some settings but not others.

Public reporting is the other common source of information on potholes. In South Africa, the national pothole campaign Operation Vala Zonke, launched in August 2022, introduced a mobile application through which members of the public report potholes to the South African National Roads Agency \citep{mbalula2022valazonke}. In Zambia, ROSMA, a road safety application developed in Ndola, lets drivers report hazards, including potholes, on a map \citep{ernkate2024rosma}. Reports of this kind depend on road users taking the trouble to submit them and are, by their nature, neither systematic nor complete.

\subsection{Vision-Based Pothole and Road Damage Detection}
Early vision-based methods used hand-crafted image processing. \citet{koch2011pothole} segmented asphalt pavement images into defect and non-defect regions and used shape and texture to identify potholes. \citet{nienaber2015detecting} applied a road colour model, Canny edge detection and contour detection to footage from a window-mounted camera at speed in South Africa, reporting a precision of 81.8\% and a recall of 74.4\%. \citet{jo2015pothole} proposed a pothole detection system for a commercial black-box camera mounted on the windscreen.

Deep learning detectors have since replaced hand-crafted methods. \citet{maeda2018road} released a dataset of road damage images captured with smartphones in Japanese municipalities and trained object detectors on it. \citet{arya2021deep} extended the work to India and the Czech Republic and showed that models trained on one country's roads transfer imperfectly to another's, which motivated multi-country training. The resulting Road Damage Dataset 2022 (RDD2022) comprises 47,420 images from six countries annotated with more than 55,000 instances of longitudinal, transverse and alligator cracks and potholes \citep{arya2024rdd2022}, and was released for the Crowdsensing-based Road Damage Detection Challenge \citep{arya2022crddc}. Single-stage detectors of the You Only Look Once (YOLO) family \citep{redmon2016yolo}, now maintained by Ultralytics \citep{jocher2023yolov8,jocher2024yolo11}, dominate recent work. \citet{ma2022computer} review the field and conclude that convolutional neural networks have overtaken classical two-dimensional image processing for pothole detection. None of the countries in RDD2022 is in Africa.

\subsection{Geolocating Detections from Dashcam Video}
A detection is useful to a road agency only if it can be placed on a map. \citet{sahoo2025iwatchroad} present iWatchRoad, which detects potholes in dashcam footage recorded in India, uses OCR to read the timestamp printed on each frame and synchronises it with a separately recorded GPS log, and visualises the results on OpenStreetMap \citep{openstreetmap2026}. \citet{josan2026realtime} detect road conditions with YOLOv11 on video from a car's built-in dashcam and geotag the detections, as a prototype on a university campus. Both approaches require either a separate positioning log or access to the vehicle's own telemetry. Furthermore, a pothole is typically visible in many consecutive frames, so a detector applied frame by frame reports the same defect several times; counts of detections therefore overstate the number of potholes unless repeated detections are associated.

\subsection{Road Damage Detection in Developing-Country Settings}
\citet{kyem2024advancing} collected footage of about 51~km of roads in Kumasi, Ghana, and trained a YOLOv5 detector \citep{jocher2020yolov5} with an attention module, framing their work explicitly around the constraints of road agencies in developing countries. \citet{nienaber2015detecting} made a similar argument for South Africa a decade earlier. In Zambia, the authors' capstone project \citep{daka2024pothole} trained binary image classifiers on Lusaka dashcam frames mixed with public images; the classifiers were evaluated on frames cut from the same videos as the training frames, and no detection, positional or counting evaluation was reported.

\subsection{Summary}
Prior work has made pothole detection from vehicle-mounted cameras routine, and public datasets now cover several countries. However, the countries covered are outside Africa, geolocation in recent dashcam studies relies on positioning logs or telemetry that consumer dashcams rarely expose, and few studies ground their design in the stated needs of the road agencies they intend to serve. In this work, we build on prior work by eliciting requirements from Zambia's road authorities, recovering positions from the burned-in overlay of a consumer dashcam alone, merging repeated detections into unique potholes, and evaluating public detectors on Zambian roads at network scale.

\section{Methodology}\label{sec:methodology}
As earlier outlined, the goal of this study was to investigate whether footage from a consumer dashcam can be turned into a pothole inventory that is useful to Zambian road agencies.

\subsection{Research Design}\label{sec:design}
The study followed a design science research approach, in which an artefact---here the pipeline and the Road Condition Monitor---is built to address a practical problem and then evaluated \citep{hevner2004design}. Within it, a sequential mixed-methods design was used \citep{creswell2018designing}: a qualitative strand elicited requirements from the road authorities (2024; RQ1), the artefact was developed in response (2024--2026), and a quantitative strand evaluated it on Zambian footage (2026; RQ2 to RQ5). The two strands were integrated at the point of evaluation: the requirements derived from the interviews were turned into the evaluation criteria for RQ2 to RQ5, as outlined in Table~\ref{tab:traceability}, and the results were related back to the requirements in Section~\ref{sec:discussion}. The qualitative strand is small, with two organisations and four participants, and is therefore used to set requirements rather than to generalise.

\begin{table}[!htbp]
\centering
\caption{Integration of the two strands: requirements from the interviews (Table~\ref{tab:requirements}), the research question that evaluates each, and the evaluation criterion used. G1 to G3 are the ground truths described in Section~\ref{sec:evaluation}: annotated test frames (G1), unique potholes on stretches of road (G2) and transcribed overlays (G3).}
\label{tab:traceability}
\small
\begin{tabularx}{\textwidth}{llX}
\toprule
Requirements & RQ & Evaluation criterion \\
\midrule
R2, R3 & RQ2 & Field-level accuracy of speed, position, date and time read from the overlay, against hand transcriptions (G3) \\
R1 & RQ3 & Precision, recall and mean average precision (mAP) of detectors on Zambian test frames, by region, light and road class (G1) \\
R8 & RQ4 & Error in the number of unique potholes per stretch, duplicates and wrong merges, against track-level annotation (G2) \\
R4, R6, R9 & RQ5 & Coverage, throughput, turnaround and cost per kilometre on a commodity computer \\
R5, R7 & -- & Addressed in the design of the Road Condition Monitor (Section~\ref{sec:architecture}); not measured \\
\bottomrule
\end{tabularx}
\end{table}

\subsection{Requirements Elicitation}\label{sec:req-method}
In order to understand how roads are currently monitored in Zambia, semi-structured interviews were held with the two authorities responsible for the roads of Lusaka, the LCC and the RDA. Both organisations and participants were selected by purposive expert sampling: the organisations because they are responsible for the roads on which most of the footage was recorded, and the participants because they monitor or plan the maintenance of those roads. A research introductory letter from the University of Zambia was issued on July 22, 2024, and inquiry letters were sent to both organisations on August 12, 2024. The LCC interview was held at the Civic Centre, Lusaka, on August 28, 2024, with a civil engineer from the road maintenance and drainage engineering department (LCC-P1). The RDA interview was held at the RDA headquarters on August 29, 2024, with two staff from periodic maintenance (RDA-P1 and RDA-P2) and an engineer from network planning (RDA-P3). The interview guide, reproduced in \ref{app:guide}, covered the participants' roles, current monitoring techniques, staffing and vehicles, frequency, documentation, time and cost per stretch, challenges, and their views on a dashcam-based system with automatic detection. Follow-up questions asked about further improvements and public uploads. Both interviews were audio-recorded and transcribed by the project team.

The transcripts were analysed using reflexive thematic analysis, following the six phases outlined by \citet{braun2006using}: familiarisation with the data, generation of initial codes, searching for themes, reviewing themes, defining and naming themes, and writing up. Codes were applied deductively to five areas set by the interview guide---current practice, pain points, data and reporting needs, constraints and stated requirements---and inductively to anything else raised by the participants. Claude (Anthropic) proposed first-pass codes and candidate themes from the transcripts; all codes, themes and supporting quotations were verified by the authors against the transcripts. Requirements were then derived from the themes and traced to them, as reported in Section~\ref{sec:res-requirements}. Given that two organisations and four participants took part, the analysis is reported as requirements elicitation rather than as a general qualitative study, and saturation is not claimed.

\subsection{Artefact Development}\label{sec:artefact}
The artefact comprises a processing pipeline, which turns dashcam clips into geolocated detections, and a web application that publishes them. Both are summarised here; the fine detail is documented in the code repository \citep{datalab2026potholecode}.

\subsubsection{Pipeline}\label{sec:pipeline}
\begin{figure}[ht]
\centering
{\setlength{\fboxsep}{4pt}\setlength{\fboxrule}{0.4pt}\fbox{%
\begin{tikzpicture}[node distance=4mm and 3mm, box/.style={draw, rounded corners=2pt, fill=gray!8, align=center, font=\scriptsize, minimum height=11mm, text width=25mm, inner sep=2pt}, arr/.style={-{Stealth[length=2mm]}, thick}]
\node[box] (clips) {Dashcam clips\\(one folder per run)};
\node[box, right=of clips] (kf) {Keyframes\\(every 30th frame)};
\node[box, right=of kf] (ocr) {Overlay OCR,\\error-correcting parser};
\node[box, right=of ocr] (filt) {Spatio-temporal filters,\\interpolation};
\node[box, below=7mm of filt] (det) {Pothole detection\\(YOLO, ONNX, CPU)};
\node[box, left=of det] (merge) {Merging within\\15~m};
\node[box, left=of merge] (area) {Area attribution\\(ward to province)};
\node[box, left=of area] (pub) {Upload \mbox{GeoJSON} and\\crops; public map};
\draw[arr] (clips) -- (kf); \draw[arr] (kf) -- (ocr); \draw[arr] (ocr) -- (filt); \draw[arr] (filt) -- (det);
\draw[arr] (det) -- (merge); \draw[arr] (merge) -- (area); \draw[arr] (area) -- (pub);
\end{tikzpicture}}}
\caption{Pipeline from a folder of dashcam clips to a published survey run. All stages up to area attribution run offline on a commodity computer; only the small outputs are uploaded to the server. OCR: optical character recognition; YOLO: You Only Look Once; ONNX: Open Neural Network Exchange; CPU: central processing unit.}
\label{fig:pipeline}
\end{figure}
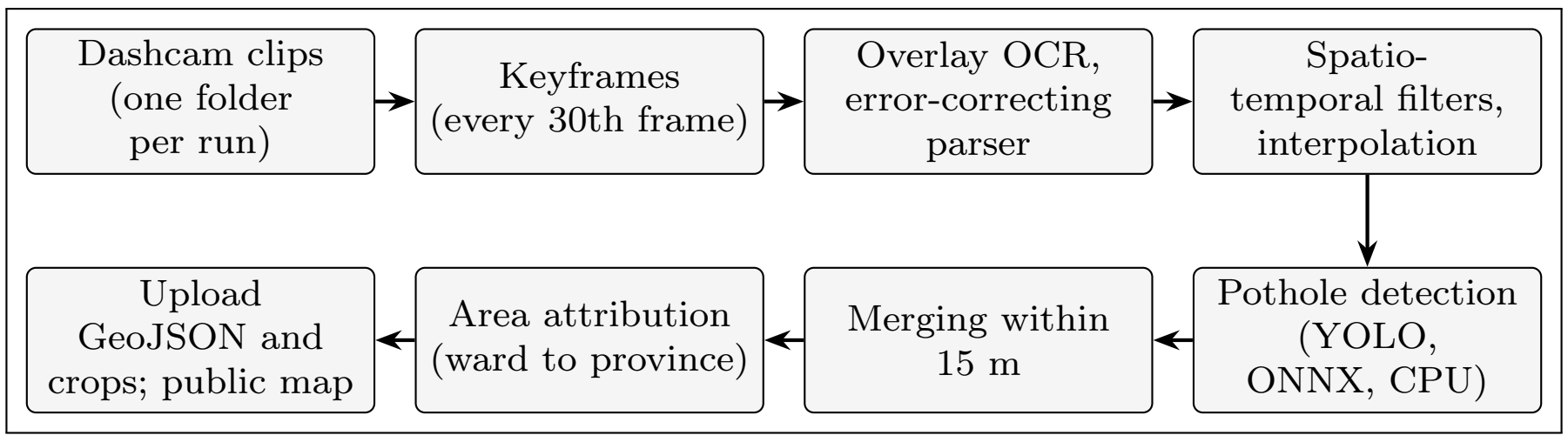

The pipeline turns a folder of dashcam clips---for example, one day of driving---into a survey run. It was implemented in Python \citep{python2026} and runs on a commodity computer; the code is available in its repository \citep{datalab2026potholecode}. Each clip passes through six stages offline, from keyframe extraction to area attribution, and only the resulting outputs are uploaded to the server (Figure~\ref{fig:pipeline}). The six stages are as follows.

\paragraph{Keyframes} Every 30th frame was extracted with OpenCV \citep{bradski2000opencv}: one frame per second at 30 frames per second, the rate of the 2026 footage, and two per second at 60 frames per second, the rate of the 2023 and 2024 footage.

\begin{figure}[!tbp]
\centering
\includegraphics[width=0.85\textwidth,trim={0 150bp 0 0},clip]{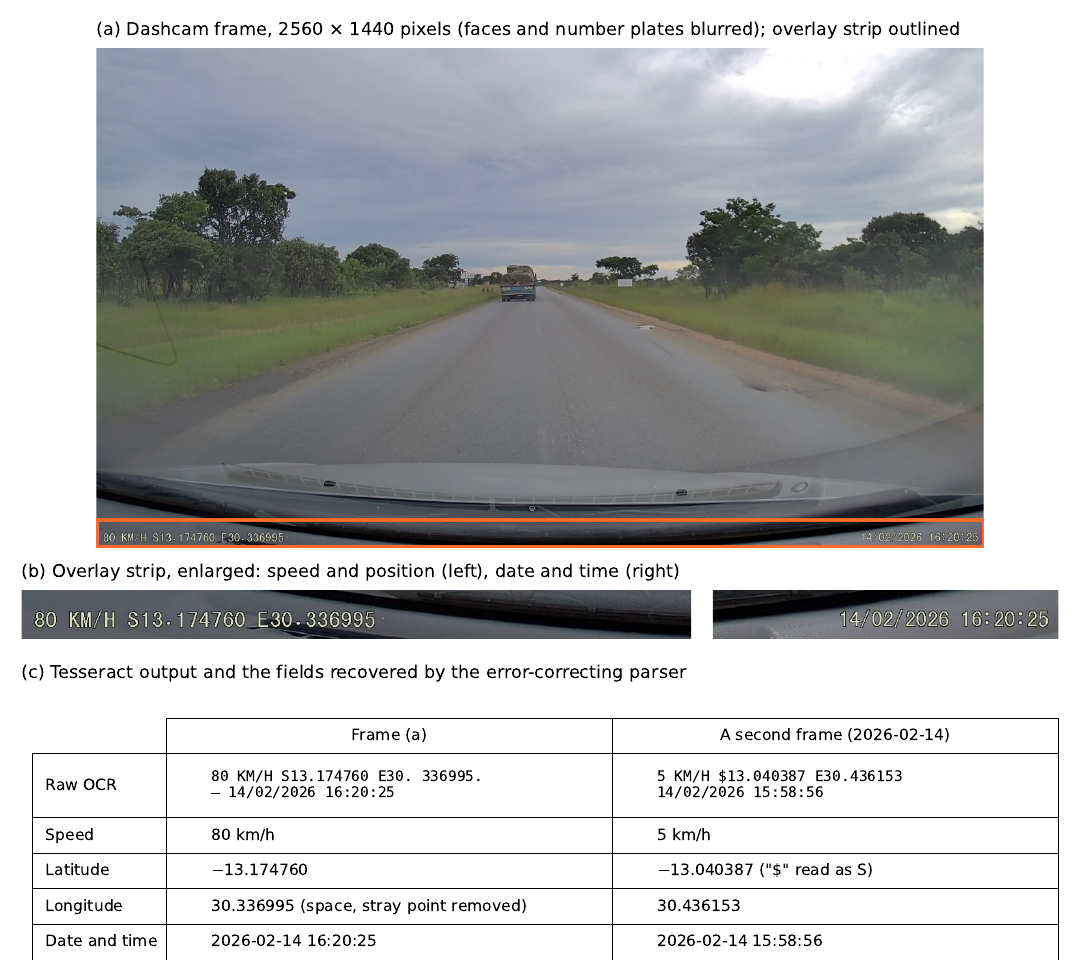}
\caption{Positions read from the text burned into the dashcam video. (a)~A keyframe from the trip from Chinsali to Lusaka on February 14, 2026, with faces and number plates blurred; and (b)~the overlay strip, which carries speed, latitude, longitude, date and time. The text read from this keyframe is given in Table~\ref{tab:ocr}.}
\label{fig:overlay}
\end{figure}

\paragraph{Overlay reading} The overlay strip of each keyframe was read with the Tesseract OCR engine \citep{smith2007overview}. Raw OCR output frequently confuses characters in the overlay's font, so an error-correcting parser was implemented. Algorithm~\ref{alg:overlay} outlines the procedure. The strip is read with up to four brightness thresholds, stopping at the first reading that gives a position, a date and a time. The parser tries every candidate coordinate pair in the OCR text and keeps the first pair that falls inside Zambia, which serves as a check on the characters that it has repaired; for example, O is read as 0, l as 1 and ``/'' as 7, and misread hemisphere letters and decimal points are accepted (\ref{app:params}). For instance, the longitude of the keyframe in Figure~\ref{fig:overlay}(a) was read with an extra space and a stray point, and the ``S'' of a second keyframe was read as ``\$''; the parser recovered every field in both cases (Table~\ref{tab:ocr}).

\begin{algorithm}[!tbp]
\caption{Reading the overlay of one keyframe}\label{alg:overlay}
\small
\begin{algorithmic}[1]
\Require keyframe $F$
\Ensure reading $r$ (position, and date, time and speed where legible), or \textit{none}
\State $S \gets$ bottom 5.5\% of $F$, in greyscale and enlarged two times; \quad $best \gets$ \textit{none}
\For{each brightness threshold $\theta$ in (140, 180, 110, automatic)}
  \State $r \gets$ \Call{Parse}{OCR of $S$ made black and white at $\theta$}
  \If{$r$ has a position, date and time} \Return $r$ \EndIf
  \If{$best$ is \textit{none}} $best \gets r$ \EndIf
\EndFor
\State $r \gets$ \Call{Parse}{OCR of the left 60\% of $S$, followed by OCR of the right 40\%}
\If{$r$ has a position, and either has a date and time or $best$ is \textit{none}} $best \gets r$ \EndIf
\State \Return $best$
\Statex
\Function{Parse}{text $T$}
  \For{each latitude candidate $a$ in $T$} \Comment{letter, degrees, separator, decimals}
    \State $b \gets$ first longitude candidate in the 25 characters after $a$; if there is none, try the next $a$
    \State replace characters commonly misread for digits in $a$ and $b$
    \State if the degrees of $a$ or $b$ are outside Zambia, exchange 3 and 8, or 0 and 6, where this brings them inside
    \If{$(a,b)$ lies inside Zambia} $p \gets (a,b)$; stop searching \EndIf
  \EndFor
  \If{no $p$ was found} \Comment{the letters S and E were lost}
    \State $p \gets$ first two decimal numbers in a row, taken as south and east, if they lie inside Zambia
  \EndIf
  \If{no $p$ was found} \Return \textit{none} \EndIf
  \State \Return $p$, with the date and time if they are valid, and the number before ``KM/H'' as the speed
\EndFunction
\end{algorithmic}
\end{algorithm}

\begin{table}[!tbp]
\centering
\caption{Raw Tesseract output and the fields recovered by the error-correcting parser for the keyframe in Figure~\ref{fig:overlay}(a) and for a second keyframe of the same trip.}
\label{tab:ocr}
\footnotesize
\begin{tabular}{@{}p{0.2\textwidth}p{0.37\textwidth}p{0.37\textwidth}@{}}
\toprule
Field & Keyframe in Figure~\ref{fig:overlay}(a) & Second keyframe \\
\midrule
Raw OCR: speed and position & \texttt{80 KM/H S13.174760 E30. 336995.} & \texttt{5 KM/H \$13.040387 E30.436153} \\
Raw OCR: date and time & \texttt{14/02/2026 16:20:25} & \texttt{14/02/2026 15:58:56} \\
\midrule
Speed & 80~km/h & 5~km/h \\
Latitude & 13.174760$^\circ$~S & 13.040387$^\circ$~S (``\$'' read as S) \\
Longitude & 30.336995$^\circ$~E (space and stray point removed) & 30.436153$^\circ$~E \\
Date and time & February 14, 2026, 16:20:25 & February 14, 2026, 15:58:56 \\
\bottomrule
\end{tabular}
\end{table}

\paragraph{Spatio-temporal filters} Positions that pass the parser can still be wrong, so three steps were applied in sequence, as set out in Algorithm~\ref{alg:filter}. First, a position was rejected as an outlier if it lay more than $300 + 35\,\Delta t$ metres from the median of the five keyframes on either side, where $\Delta t$ is the median time difference to those keyframes in seconds; 35~m/s is 126~km/h, so that a position is not rejected for ordinary driving. Secondly, a position was rejected as a digit flip if its latitude or longitude differed from the median of the twenty keyframes on either side in exactly one digit worth at least 0.01$^\circ$ and the jump was too far to have been driven; this filter was motivated by runs of frames on June 16, 2026 whose longitude had been misread by exactly 0.04$^\circ$, about 4.3~km. Finally, keyframes whose position was unreadable or rejected were not discarded at once: their position was interpolated in video time between good fixes at most 10~s apart, and flagged as interpolated. Times were taken from the video clock, aligned to the overlay by the median difference between the two, so that a misread time does not matter. Routes were cleaned by dropping one-point spikes and by splitting lines at jumps of more than 1~km, discarding pieces of fewer than five points.

\begin{algorithm}[!tbp]
\caption{Correcting the positions of one clip}\label{alg:filter}
\small
\begin{algorithmic}[1]
\Require keyframes $1,\dots,n$ of a clip with video times $t_i$ and readings $r_i$, some of them \textit{none}
\Ensure a position for each keyframe, marked as read or interpolated, or the keyframe left out
\Statex $m_i$: median position of a set of neighbours of $i$; \; $\Delta_i$: median of $|t_j - t_i|$ over them; \; $d$: great-circle distance
\For{each keyframe $i$ with a reading} \Comment{outliers}
  \State neighbours $\gets$ up to 5 readings on either side of $i$
  \If{there are at least 3 neighbours and $d(r_i, m_i) > 300 + 35\,\Delta_i$ metres} reject $r_i$ \EndIf
\EndFor
\For{each keyframe $i$ whose reading was not rejected} \Comment{digit flips}
  \State neighbours $\gets$ up to 20 readings on either side of $i$, leaving out rejected ones
  \If{there are at least 6 neighbours, the latitude or longitude of $r_i$ differs from $m_i$ in exactly one digit worth at least 0.01$^\circ$, and $d(r_i, m_i) > 300 + 35\,\Delta_i$ metres} reject $r_i$ \EndIf
\EndFor
\For{each keyframe $i$ with no reading or a rejected one} \Comment{interpolation}
  \State $a, b \gets$ nearest accepted readings before and after $i$
  \If{both exist and $t_b - t_a \leq 10$~s}
    \State position of $i \gets r_a + \frac{t_i - t_a}{t_b - t_a}\,(r_b - r_a)$, marked as interpolated
  \Else{} leave out keyframe $i$
  \EndIf
\EndFor
\State $c \gets$ median of (overlay time $-$ video time) over the keyframes with a legible time
\State time of each keyframe $i \gets c + t_i$
\end{algorithmic}
\end{algorithm}

\paragraph{Detection} Each keyframe was passed to a pothole detector, by default Samdutse/\allowbreak pothole-yolov8 \citep{samdutse2023potholeyolov8}, a YOLOv8s model (the small variant of YOLOv8 \citep{jocher2023yolov8}) with a single class, pothole, published on the Hugging Face model hub \citep{huggingface2026hub}, exported to the Open Neural Network Exchange (ONNX) format \citep{onnx2026} and run with ONNX Runtime \citep{onnxruntime2026} on the central processing unit (CPU). Keyframes were letterboxed to 640$\times$640 pixels, that is, scaled to fit and padded, and non-maximum suppression, which keeps only the most confident of several overlapping boxes, was applied at an intersection over union (IoU, the area shared by two boxes divided by the area they cover together) of 0.7. The live application keeps detections with a confidence of at least 0.4.

\paragraph{Merging} Detections closer than 15~m to one another within a survey run were merged; the most confident detection was kept, with a count of the keyframes in which the pothole was seen. Detections from different survey runs are not merged with one another, so a pothole passed on several runs appears once for each. Merging can join neighbouring potholes less than 15~m apart, which is evaluated in Section~\ref{sec:res-unique}.

\paragraph{Area attribution} Each merged detection was attributed to a province, district, constituency and ward from the 2016--2021 electoral boundaries of the DataLab Zambia Electoral Geospatial Dataset \citep{phiri2026electoral}, simplified to about 50~m, using a point-in-polygon lookup. This ties each pothole to an accountable local authority and elected representative. Because the layer predates the districts created since 2021, stretches of road now in Rufunsa, Sinda or Chikankata districts are attributed to the districts they belonged to in 2016--2021. The layer attributes some detections on the 2024 runs to Chilanga, whereas those on the Chilanga part of the Lusaka and Chilanga run of August 4 to 6, 2026 fall under Kafue.

\subsubsection{System Architecture and Deployment}\label{sec:architecture}
\begin{figure}[!htbp]
\centering
{\setlength{\fboxsep}{4pt}\setlength{\fboxrule}{0.4pt}\fbox{%
\begin{tikzpicture}[x=1cm, y=1cm,
  box/.style={draw, rounded corners=2pt, fill=gray!8, align=center, font=\scriptsize, minimum height=9.5mm, text width=32mm, inner sep=2pt},
  small/.style={box, text width=27mm},
  lane/.style={draw=gray!70, rounded corners=3pt, dashed},
  head/.style={font=\scriptsize\bfseries, align=center},
  lab/.style={font=\scriptsize, align=center, inner sep=2pt},
  arr/.style={-{Stealth[length=2mm]}, thick}, both/.style={{Stealth[length=2mm]}-{Stealth[length=2mm]}, thick}]
\draw[lane] (-1.8,0.7) rectangle (1.8,-6.35);
\draw[lane] (2.8,0.7) rectangle (6.4,-6.35);
\draw[lane] (7.4,0.7) rectangle (11.0,-6.35);
\node[head] at (0,0.42) {Computer (offline)};
\node[head] at (4.6,0.42) {DataLab server};
\node[head] at (9.2,0.42) {Public access};
\node[box] (clips) at (0,-0.4) {Dashcam clips\\(read only)};
\node[box] (read) at (0,-1.75) {Keyframes; overlay OCR,\\parser and filters};
\node[box] (det) at (0,-3.1) {Pothole detection\\(YOLOv8s, ONNX Runtime)};
\node[box] (merge) at (0,-4.45) {Merging within 15~m;\\area attribution};
\node[box] (job) at (0,-5.75) {Survey run: GeoJSON,\\routes and crops};
\draw[arr] (clips) -- (read); \draw[arr] (read) -- (det); \draw[arr] (det) -- (merge); \draw[arr] (merge) -- (job);
\node[box] (web) at (4.6,-0.55) {Apache HTTP Server:\\static web front end,\\forwards API requests};
\node[box] (api) at (4.6,-3.1) {FastAPI service:\\stored results as JSON\\(no detection here)};
\node[box] (db) at (4.6,-5.75) {SQLite database\\and close-up crops};
\draw[both] (web) -- (api); \draw[both] (api) -- (db);
\draw[arr] (job) -- node[lab, above] {SSH} (db);
\node[box] (user) at (9.2,-0.55) {Web browser: map,\\Statistics page and\\CSV download};
\node[box] (mirror) at (9.2,-5.75) {Static mirror\\(GitHub Pages)};
\draw[both] (web) -- node[lab, above] {HTTPS} (user);
\draw[arr] (mirror) -- node[lab, left] {HTTPS} (user);
\draw[arr] (job.south) -- (0,-6.75) -- node[lab, below] {static export} (9.2,-6.75) -- (mirror.south);
\draw[lane] (-1.8,-7.35) rectangle (11.0,-9.1);
\node[head, anchor=west] at (-1.7,-7.63) {Evaluation (separate from the live application)};
\node[small] (fr) at (-0.25,-8.43) {Sampled frames; faces\\and plates blurred};
\node[small] (lt) at (3.0,-8.43) {Labelling tool\\(DataLab server)};
\node[small] (gt) at (6.25,-8.43) {Ground truths\\G1, G2 and G3};
\node[small] (ev) at (9.45,-8.43) {Evaluation: overlay,\\detectors, merging};
\draw[arr] (fr) -- (lt); \draw[arr] (lt) -- (gt); \draw[arr] (gt) -- (ev);
\draw[arr] (clips.west) -- (-2.1,-0.4) -- (-2.1,-8.43) -- (fr.west);
\end{tikzpicture}}}
\caption{Architecture of the system. The detector runs offline, before publication, on a commodity computer; the server stores and serves finished survey runs. The YOLO11 models of Section~\ref{sec:detectors} belong to the evaluation and are not deployed. API: application programming interface; CSV: comma-separated values; HTTPS: Hypertext Transfer Protocol Secure; JSON: JavaScript Object Notation; OCR: optical character recognition; SSH: Secure Shell.}
\label{fig:architecture}
\end{figure}
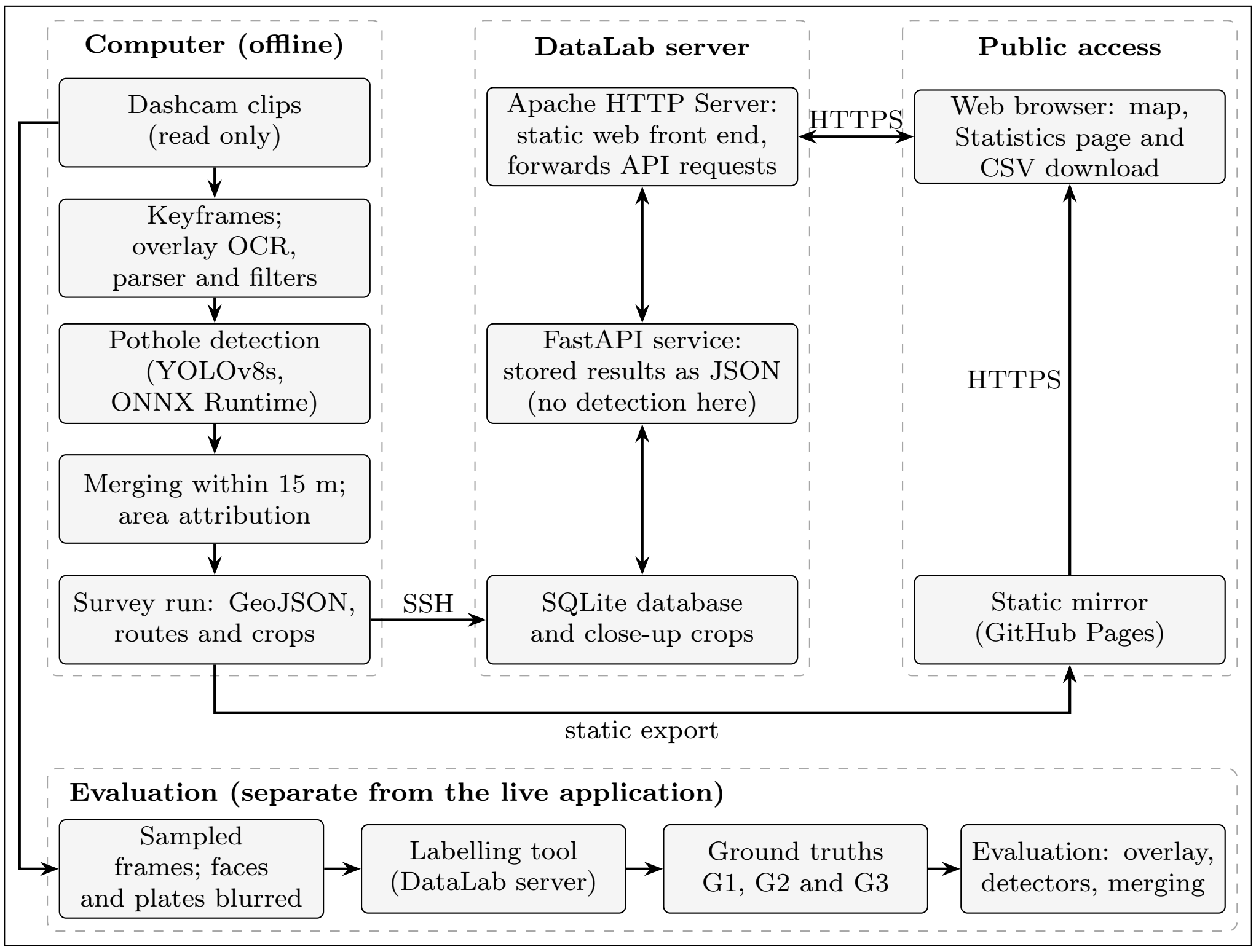

\begin{figure}[!tbp]
\centering
\includegraphics[width=\textwidth]{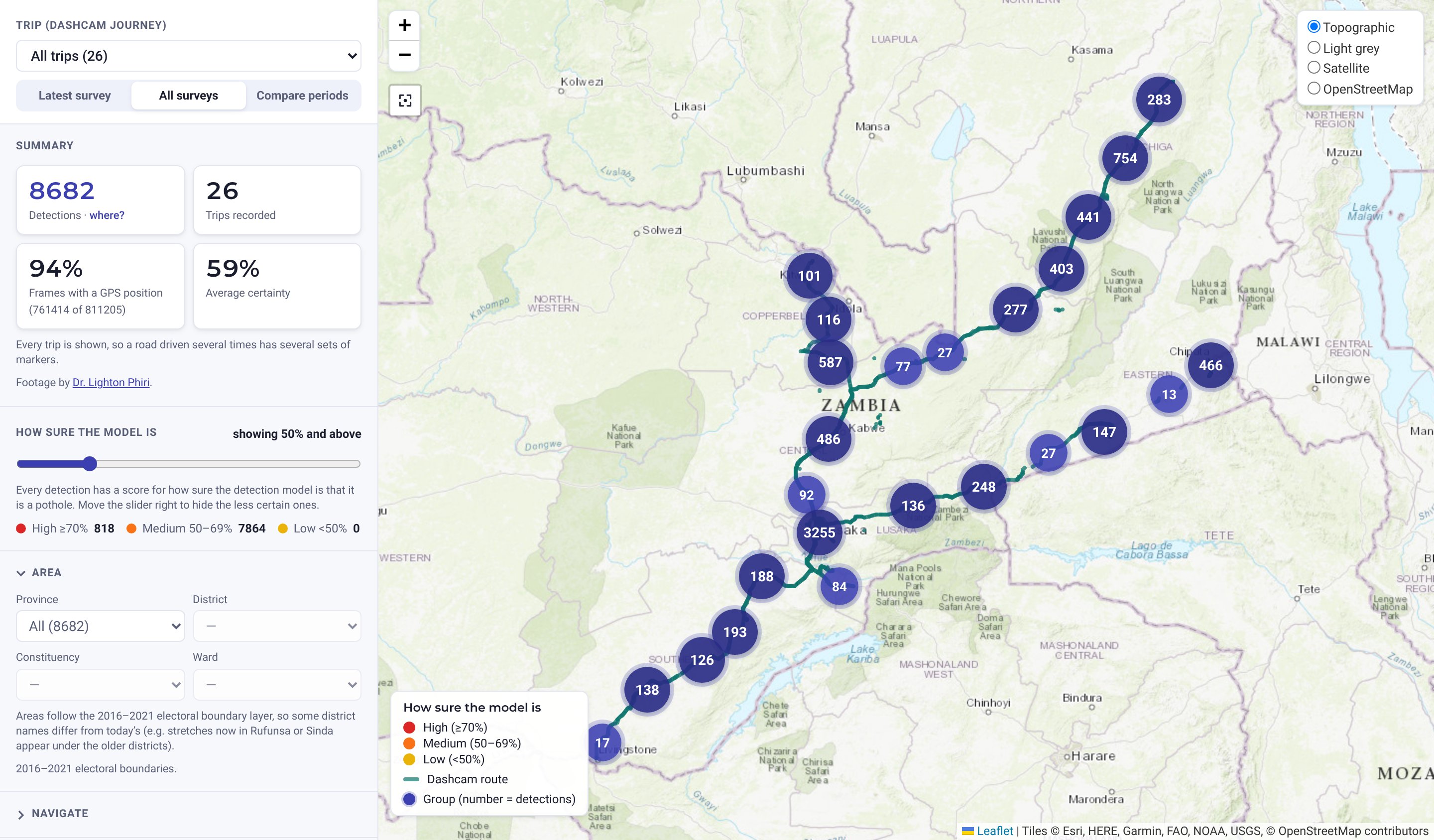}
\caption{The Road Condition Monitor \citep{datalab2026roadconditionmonitor}, in its ``All surveys'' view on December 22, 2026: the twenty-six published survey runs (17,674 merged detections, of which 8,682 are shown at the default of 50\% and above), with detections grouped on the map, the filter ``How sure the model is'' and the filter by area. Map tiles: Esri, HERE, Garmin, FAO, NOAA, USGS and OpenStreetMap contributors.}
\label{fig:app}
\end{figure}

\begin{figure}[!tbp]
\centering
\includegraphics[width=\textwidth]{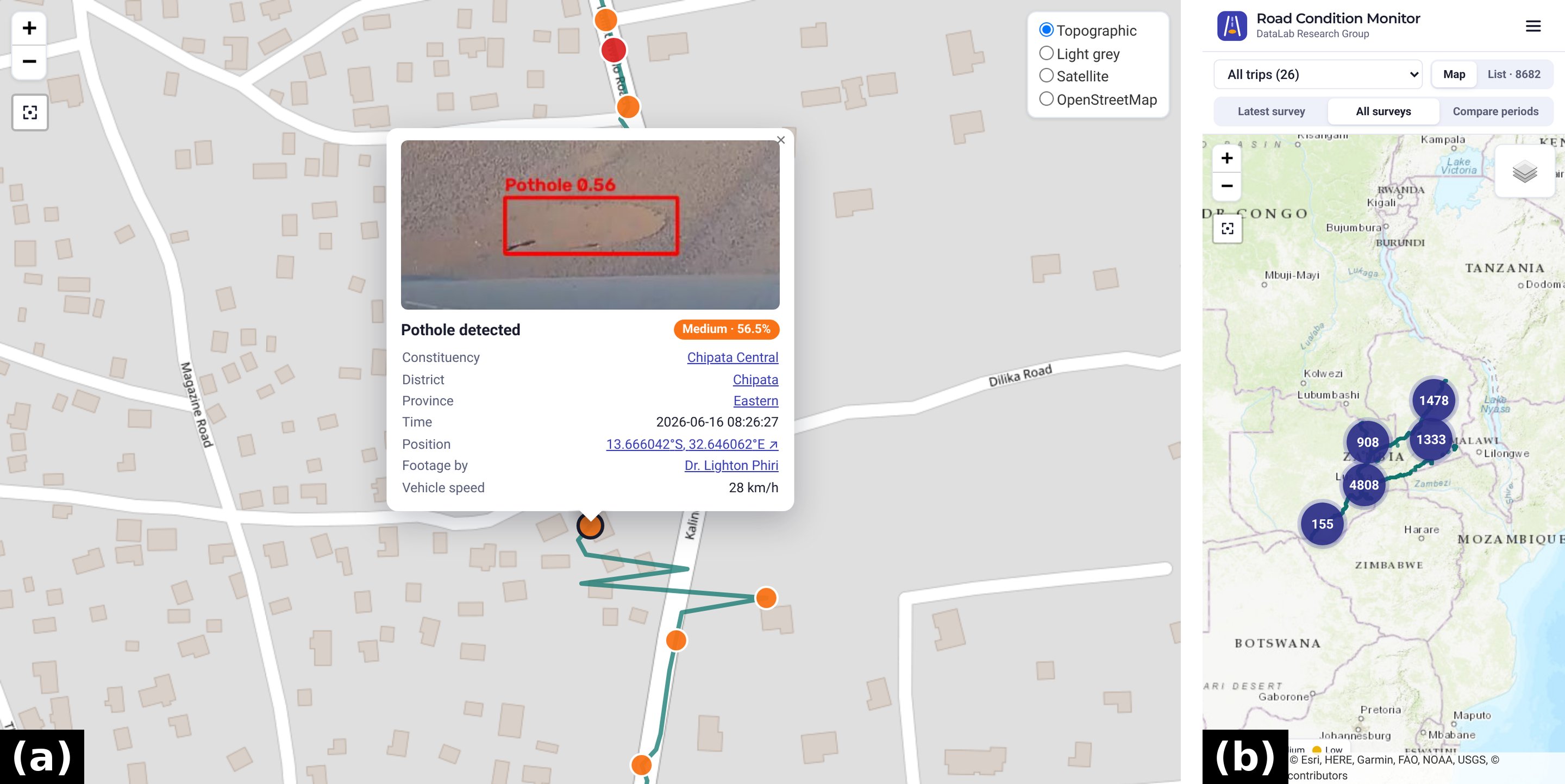}
\caption{Detail of the Road Condition Monitor on December 22, 2026. (a)~A detection on the Chipata run of June 16, 2026, with its close-up crop of the road surface, its constituency, district and province, time, position and vehicle speed (where they could be matched, the ward, the 2026 member of parliament, the councillor and the mayor are also shown); (b)~the map of Figure~\ref{fig:app} on a phone.}
\label{fig:appdetail}
\end{figure}

\begin{figure}[!tbp]
\centering
\includegraphics[width=\textwidth]{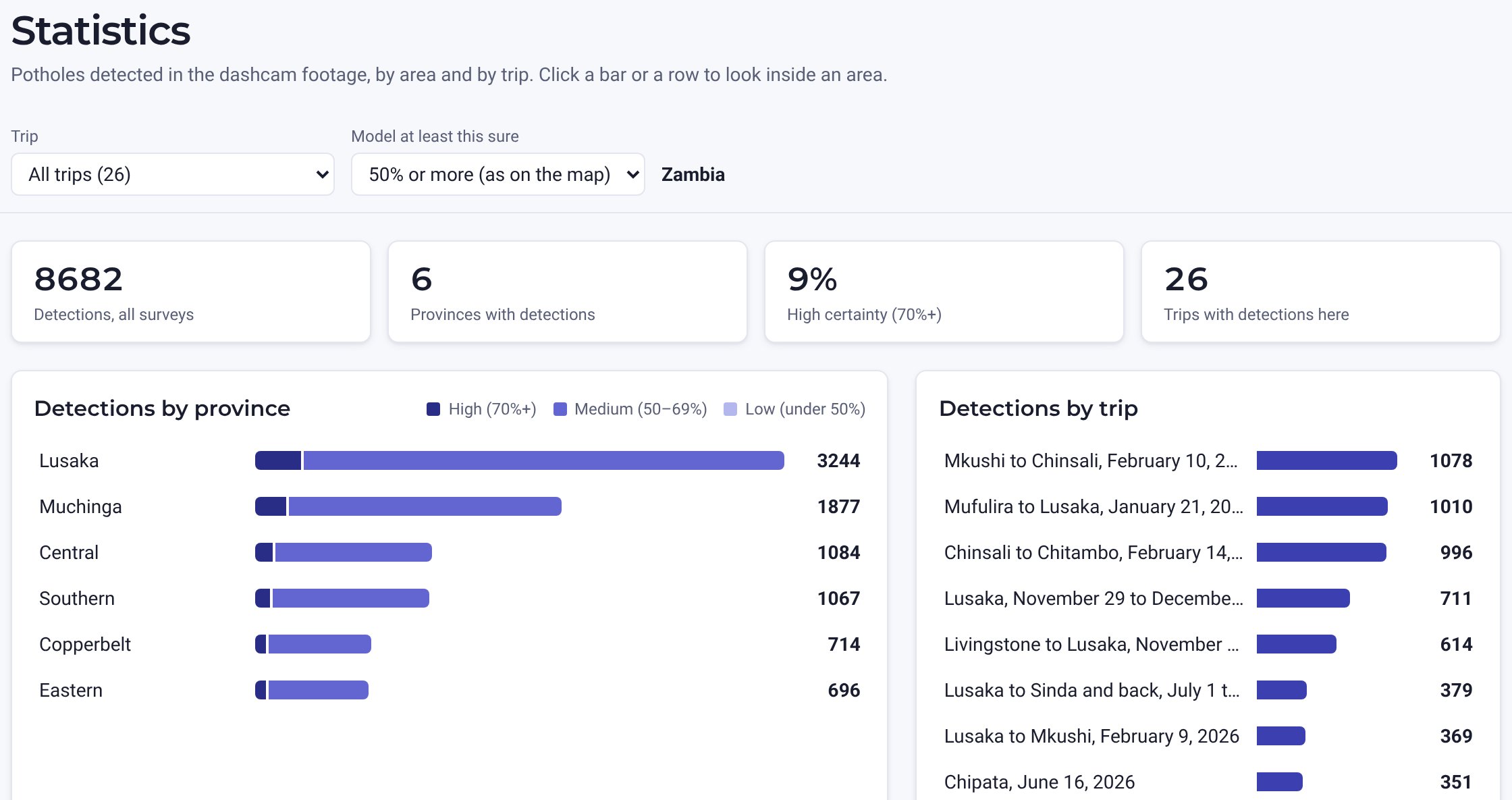}
\caption{The Statistics page of the Road Condition Monitor on December 22, 2026, with detections by province and by trip at the map's default of 50\% and above.}
\label{fig:appstats}
\end{figure}

Processing and publishing were deliberately separated, as a design choice for low-resource hosting: the computationally demanding stages run offline, and the server only stores and serves finished survey runs (Figure~\ref{fig:architecture}). Clips were processed offline in resumable survey runs on a commodity computer, in this study a Lenovo ThinkPad T14 Gen~2 laptop without a graphics processing unit; only small outputs---detections in GeoJSON \citep{butler2016geojson}, cleaned routes and close-up crops of the road surface---were copied to the server over a Secure Shell (SSH) connection and imported into an SQLite database \citep{sqlite2026}. Full frames and video were never published, as they contain faces and number plates. The crops are cut from the original frames; most show the road surface, but some show vehicles on which the detector fired, and the number plates and faces found in them were blurred (see the Ethics Statement). The server is a DataLab virtual machine with one virtual CPU and 1.9~GB of memory, shared with the research group's website; the application programming interface (API) runs under FastAPI \citep{fastapi2026} at the lowest scheduling priority with a memory cap of 1~GB, and the web front end is a static export, that is, a set of ready-made files, of the Next.js framework \citep{nextjs2026} served by the Apache HTTP Server \citep{apache2026httpd}, so that no Node.js \citep{nodejs2026} process runs on the server. Uploads through the web application require a staff token; the map is public. The detector runs only on that computer, never on the server. Every published survey run, and therefore every detection on the map, was produced with the default detector, Samdutse/\allowbreak pothole-yolov8 \citep{samdutse2023potholeyolov8}, at a confidence of 0.4; the fine-tuned YOLO11 models of Section~\ref{sec:detectors} are experiments and are not deployed. The deployed application, the Road Condition Monitor, is available on the DataLab server \citep{datalab2026roadconditionmonitor}, with a static mirror \citep{datalab2026roadconditionmirror}. It presents all survey runs on a map with a confidence filter and a filter by province, district, constituency and ward (Figure~\ref{fig:app}), lists the detections, and shows, for a selected constituency, its Member of Parliament after the 2026 general election where the boundaries could be matched unambiguously. Selecting a detection opens its close-up crop together with its area, time, position and vehicle speed, so that a user can judge whether it is a pothole, and the map can also be used on a phone (Figure~\ref{fig:appdetail}). For reporting, a Statistics page summarises detections by area and by trip and offers them for download as a comma-separated values (CSV) file (Figure~\ref{fig:appstats}). The share of keyframes that the application reports as located on the map includes interpolated positions, whereas the positioned shares reported in this paper do not. Since December 22, 2026, the map has opened on the latest survey of each road, on which a detection is hidden when a later run drove within 20~m of it in the same direction, and its ``All surveys'' view shows every run; a third view compares two years on road driven in both. This paper describes the application as it was on December 23, 2026, when the map had begun to leave out detections that are unlikely to be potholes (Section~\ref{sec:res-network}); at 50\% and above it then showed 7,999 detections in the ``All surveys'' view and 6,075 on the latest survey of each road. Totals are given before these detections were left out, unless stated otherwise.

\subsection{Evaluation}\label{sec:evaluation}
The evaluation drew on footage recorded by the corresponding author and on ground truths constructed from it. The sampling differed by step: the corpus is a convenience sample of the author's own travel (Section~\ref{sec:corpus}); the frames of the evaluation set (G1) were drawn by stratified random sampling within trips and regions (Section~\ref{sec:evalset}); the stretches of road for unique potholes (G2) were selected purposively; the overlay crops (G3) were sampled at random within day and night strata; and the clips of the network-scale run were selected greedily by the road they add.

\subsubsection{Dashcam Footage Corpus}\label{sec:corpus}
The corpus comprised two sources, both recorded by the corresponding author on his own travel; it is therefore a convenience sample of the roads he drove, not a sample of the network. The raw footage was recorded with the dashcam mounted on the windscreen of his vehicle, a Toyota Corolla saloon (model code NZE124, of the E120 generation); because the height and angle of the camera govern the apparent size of a pothole in the frame, footage from other vehicles, such as lorries or minibuses, may differ. The first source was raw footage from a windscreen-mounted VIOFO A119~V3 dashcam \citep{viofo2026a119v3}, recorded at 2560$\times$1440 pixels, at 60 frames per second in 2023--2024 and 30 frames per second in 2026, with the vehicle's speed, latitude, longitude, date and time burned into a strip at the bottom of each frame. This footage spans 22 trips, each identified by a neutral label, recorded between February 19, 2023 and August 6, 2026, and amounts to 1,518 files, 173.40~hours and about 2,163~GB (Table~\ref{tab:corpus}). Eight trips from 2026 (462 files, 52.65~hours and 712~GB, covering at least 2,030~km across seven provinces) were stored on the computer used for processing and supplied the frames of the evaluation set (Section~\ref{sec:evalset}). The remaining footage, 1,056 files (120.75~hours, 1,450.5~GB, covering at least 3,164~km), was stored on an external drive; 50 duplicate copies (the same file name and size in two folders, or on both the computer and the drive) were counted once, and three files from a bicycle-mounted camera were excluded. The twenty-six survey runs published on the Road Condition Monitor (Section~\ref{sec:res-network}) were all processed from these trips; some trips were published in part, or as more than one run, such as the journey from Chinsali to Lusaka on February 14, 2026, which was published as two.

To process the corpus at network scale within the limits of a single computer, clips were prioritised by the road they add, in a coverage-greedy selection. One keyframe per minute of every clip was read with the overlay parser described in Section~\ref{sec:pipeline}; the readable positions of each clip were joined in time order and mapped onto a grid of 100~m cells; and clips were then taken newest first, keeping a clip only if it added at least 0.5~km of cells not already covered by newer footage. Newer footage is preferred because it reflects the current condition of the road. Positions were read at 9,961 of the 10,384 probed instants (96\%). The selection kept 848 of 1,462 clips (116.36~hours), which together cover an estimated 3,409~km of distinct road, counted as 100~m cells and therefore an approximation rather than a measured road length. The probed positions also show where the corpus was recorded (Figure~\ref{fig:corpusmap}): mainly along the trunk roads from Lusaka to the Copperbelt, Livingstone, Chipata and the Muchinga corridor, and within Lusaka and Chipata.

\begin{table}[!htbp]
\centering
\caption{Trips in the raw dashcam footage (VIOFO A119~V3), 2023--2026, after removing duplicate copies. Trips are identified by neutral labels made of the date of the first recording and the places driven; a journey that filled one memory card and continued on another is counted as one trip. Distance (km) is a lower bound: the length of the track joining the positions read once a minute from every file, leaving out gaps longer than 3~km and implied speeds above 160~km/h.}
\label{tab:corpus}
\footnotesize
\setlength{\tabcolsep}{3pt}
\begin{tabular}{l>{\raggedright\arraybackslash}p{2.9cm}rrr}
\toprule
Trip & Date(s) & Files & Hours & km \\
\midrule
\multicolumn{5}{l}{\textit{2023}} \\
\texttt{trip-20230219-lusaka\_kafue\_gorge} & February~19--May~25, 2023 & 106 & 13.50 & 409.8 \\
\texttt{trip-20230522-lusaka} & May~22, 2023 & 8 & 1.24 & 23.7 \\
\texttt{trip-20230526-lusaka} & May~26--June~11, 2023 & 60 & 7.80 & 188.5 \\
\texttt{trip-20230624-lusaka} & June~24--30, 2023 & 73 & 7.82 & 134.5 \\
\texttt{trip-20230630-lusaka\_sinda} & July~1--2, 2023 & 57 & 7.41 & 319.1 \\
\texttt{trip-20230703-lusaka} & July~3--26, 2023 & 92 & 10.14 & 194.7 \\
\multicolumn{5}{l}{\textit{2024}} \\
\texttt{trip-20241107-livingstone\_lusaka} & November~7--8, 2024 & 65 & 10.16 & 432.6 \\
\texttt{trip-20241109-lusaka\_chifwema} & November~9--15, 2024 & 19 & 2.56 & 24.6 \\
\texttt{trip-20241129-lusaka} & November~29--December~6, 2024 & 76 & 10.21 & 201.6 \\
\multicolumn{5}{l}{\textit{2026}} \\
\texttt{trip-20260121-mufulira\_lusaka} & January~21, 2026 & 69 & 10.57 & 403.1 \\
\texttt{trip-20260209-lusaka\_mkushi} & February~9, 2026 & 41 & 6.25 & 258.2 \\
\texttt{trip-20260210-mkushi\_chinsali} & February~10, 2026 & 62 & 8.75 & 423.6 \\
\texttt{trip-20260211-chinsali\_lubwa\_mission} & February~11--13, 2026 & 24 & 3.29 & 75.2 \\
\texttt{trip-20260214-chinsali\_lusaka} & February~14, 2026 & 114 & 15.57 & 749.3 \\
\texttt{trip-20260315-lusaka\_livingstone} & March~15, 2026 & 7 & 1.17 & 33.2 \\
\texttt{trip-20260616-chipata} & June~16--17, 2026 & 140 & 6.37 & 70.5 \\
\texttt{trip-20260618-lusaka\_chipata} & June~18--26, 2026 & 222 & 10.58 & 250.9 \\
\texttt{trip-20260628-lusaka} & June~28--July~9, 2026 & 74 & 10.54 & 234.3 \\
\texttt{trip-20260710-lusaka} & July~10--13, 2026 & 10 & 1.27 & 18.6 \\
\texttt{trip-20260714-lusaka\_livingstone} & July~14--16, 2026 & 62 & 9.27 & 393.1 \\
\texttt{trip-20260724-lusaka} & July~24--August~4, 2026 & 81 & 10.46 & 192.5 \\
\texttt{trip-20260804-lusaka\_chilanga} & August~4--6, 2026 & 56 & 8.47 & 162.3 \\
\midrule
Total & & 1,518 & 173.40 & $\geq$5,194.0 \\
\bottomrule
\end{tabular}
\end{table}

The second source was the corresponding author's public YouTube channel of driving videos. A listing of the channel on December 4, 2026 returned 1,187 videos (283.2~hours); classification by title identified 591 videos of driving in Lusaka (106.3~hours, 2020--2024) and 205 videos of driving elsewhere in Zambia (59.4~hours), and excluded cycling and walking videos, trailers, videos recorded in Malawi and edited uploads of the raw 2026 files. Videos uploaded in 2020--2022 were recorded with an earlier camera and carry no positional overlay; only the 2023--2024 uploads carry the VIOFO overlay. The uploads are at most 1920$\times$1080 pixels and are re-encoded by YouTube.

\subsubsection{Evaluation Set}\label{sec:evalset}
In order to evaluate the pipeline on Zambian roads, a set of frames was sampled from the corpus and annotated by hand. Frames were selected by stratified random sampling: random instants were drawn within each stratum, which was a video, a trip or, where a trip had been recorded on two memory cards, the footage of one card (seed 20261204), at least 30~s apart within a clip or video, and frames were extracted with FFmpeg \citep{ffmpeg2026} without downloading whole videos; 1,805 instants were drawn and 1,452 frames extracted. The remaining YouTube frames could not be extracted because YouTube was unreachable from where the authors were working at the time. Raw frames were taken from the original clips at their full resolution; 26 test frames from Chipata that had at first been taken from an edited, downscaled copy of one day's footage were replaced, before evaluation, by the same instants in the original clips, matched by image similarity, with their boxes rescaled; one of them, the video's title card, was removed.

\begin{figure}[!tbp]
\centering
\includegraphics[width=0.85\textwidth]{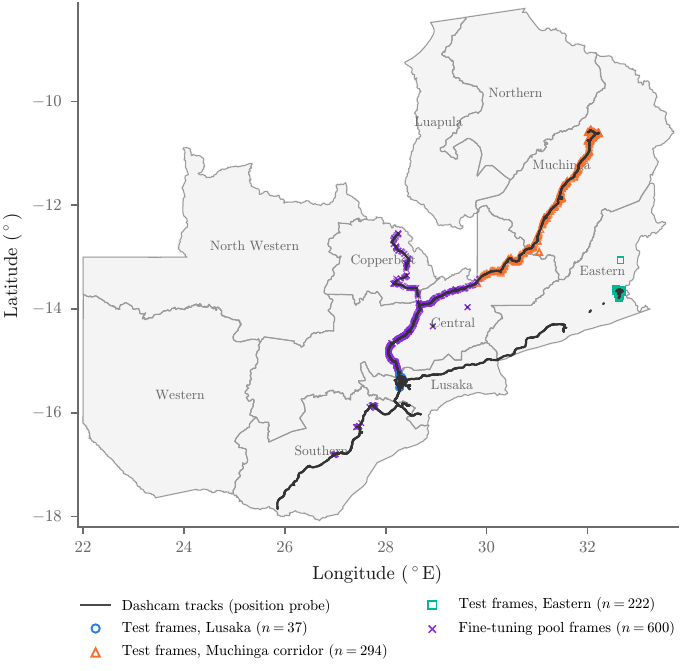}
\caption{Tracks of the raw dashcam footage, from the positions read once a minute from every clip, on Zambia's province boundaries, with the evaluation frames by test region and the frames of the fine-tuning pool. Frames are placed at the nearest probed position of their clip; the 585 Lusaka test frames from YouTube uploads without an overlay, and 35 raw test frames from clips that were not probed, have no position and are not shown.}
\label{fig:corpusmap}
\end{figure}

The set was split geographically rather than by neighbouring frames, so that no road appears on both sides of the split. The region of each frame was taken from its OCR'd position or, for uploads without an overlay, from the place named in the video title. The test split comprised three regions: the whole of Lusaka; Eastern Province around Chipata, Katete and Sinda; and the Muchinga corridor from Serenje to Chinsali and Chitambo. All other frames formed a fine-tuning pool. The test regions and the fine-tuning pool therefore do not overlap, as can be seen from the positions of the evaluation frames in Figure~\ref{fig:corpusmap}; most Lusaka test frames, which come from the YouTube uploads without an overlay, have no position and are missing from the map. As outlined in Table~\ref{tab:evalset}, the test split comprised 1,173 frames before the title card was removed, of which 57 were recorded at night, and the fine-tuning pool 600 frames: 279 from the original sample and 321 added from 480 further instants of raw footage (seed 20261207) whose positions fell in the fine-tuning regions. Added instants whose positions fell in a test region were discarded, so the test split was not changed. Test frames were sampled uniformly within strata, without detector-guided enrichment, so that recall is not biased.
All 600 frames of the fine-tuning pool were labelled, each by one student annotator; four were tagged unusable, and the remaining 596 contained 102 pothole boxes and 17 \textit{ignore} regions.

\begin{table}[!htbp]
\centering
\caption{Evaluation set before labelling, by split, region and light condition.}
\label{tab:evalset}
\small
\begin{tabular}{llrrr}
\toprule
Split & Region & Day & Night & Total \\
\midrule
Test & Lusaka & 591 & 31 & 622 \\
Test & Eastern Province & 245 & 10 & 255 \\
Test & Muchinga corridor & 280 & 16 & 296 \\
Fine-tuning pool & Other regions & 406 & 194 & 600 \\
\midrule
Total & & 1,522 & 251 & 1,773 \\
\bottomrule
\end{tabular}
\end{table}

Before any upload, faces and number plates were blurred with the EgoBlur face and licence-plate models \citep{raina2023egoblur}, run on a copy of each frame resized to 1,280 pixels on its long side, with a score threshold of 0.5 and boxes enlarged 1.15 times. A spot-check of 30 blurred frames found readable plates missed in two frames; annotators could therefore also mark any face or plate that remained readable, and the areas marked were blurred before the first release. A later search at full resolution found many more, which are blurred in the current version of the set (see the Ethics Statement).

\begin{figure}[!tbp]
\centering
\includegraphics[width=\textwidth]{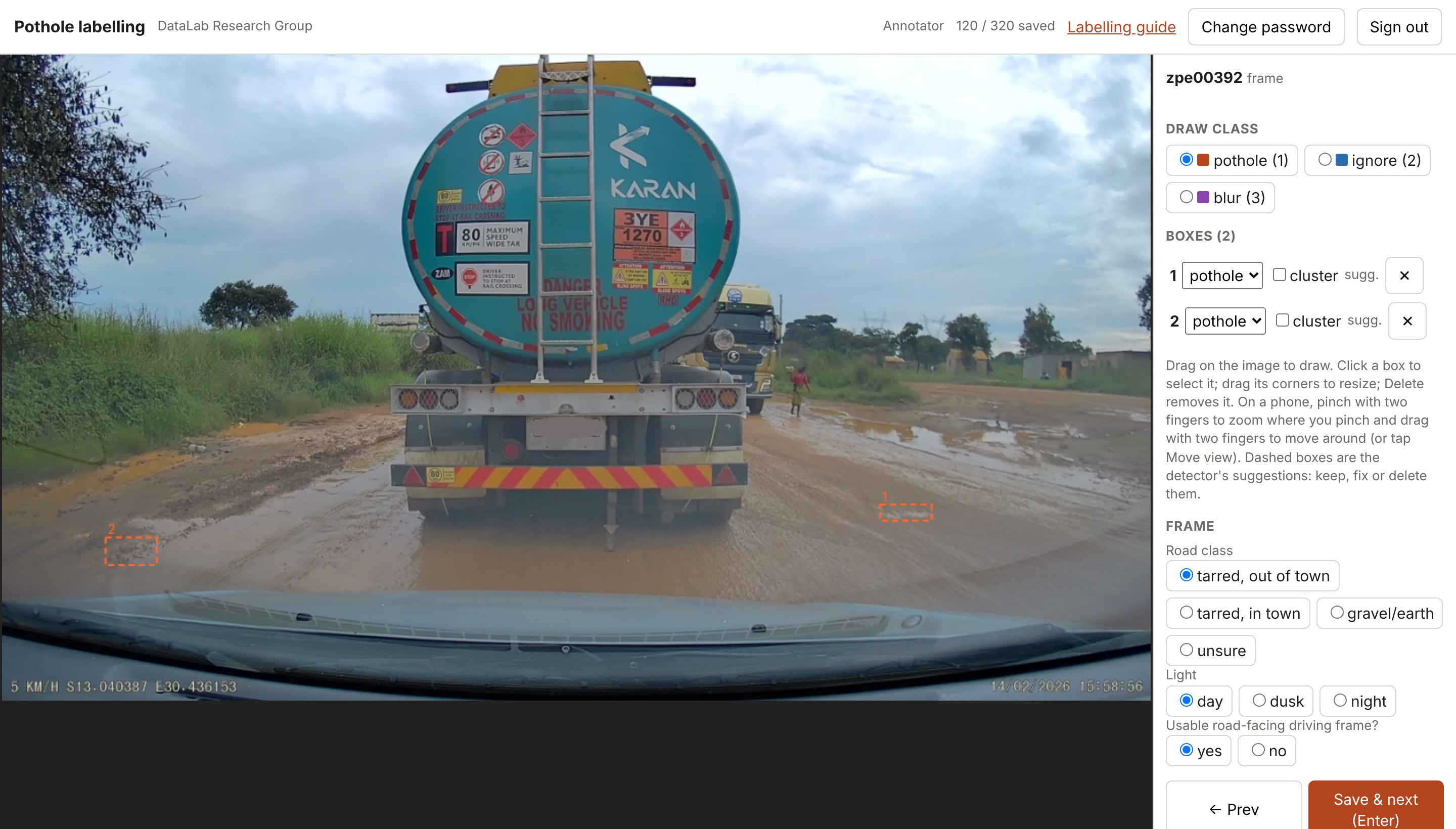}
\caption{The labelling tool, showing a blurred test frame with the default detector's two suggestions drawn dashed; on review, the right-hand suggestion was kept as a pothole and the left-hand one deleted, the box list, and the road-class, light and usability tags.}
\label{fig:labelling}
\end{figure}

Frames were labelled in a browser-based labelling tool implemented for this study and hosted on the DataLab server, so that annotators did not need to install anything (Figure~\ref{fig:labelling}). Each frame was pre-labelled by the default detector at a confidence of 0.1, and every frame was opened, corrected and saved by a human annotator; pre-labels served only as suggestions. A pothole was defined as a bowl-shaped loss of surface material with a broken edge on the carriageway or paved shoulder; cracks without material loss, patched repairs, shadows, wet patches, manholes, drains, speed humps, kerbs, divider blocks, and ruts and corrugations on gravel roads were excluded. Potholes narrower than 16 pixels in a frame of 1,920$\times$1,080 pixels (1080p), or too distant or blurred to judge, were boxed as \textit{ignore} regions. Each frame was tagged with its light condition, its road class (gravel or earth; tarred inside a town; tarred outside a town; or unsure) and whether it was usable. The four student authors labelled disjoint batches; 10\% of the test frames (117) were labelled independently by a second annotator, and the corresponding author adjudicated the labels. Because adjudication of every frame was not feasible, the review covered every test frame in which an annotator had drawn a pothole or \textit{ignore} box or the two annotators of an overlap frame disagreed (132 frames), and a random sample of 150 of the 1,041 frames the annotators had left empty; the remaining 891 empty frames kept the annotators' label, and the share of sampled empty frames in which the review found a pothole is reported as an estimate of the potholes missed in them. Frames boxed by the detectors were not used to select frames for review, because at low thresholds the detectors placed boxes on almost every frame.

Two further ground truths were constructed from the same footage. For unique potholes (G2), eight stretches of road of about 1~km each with a continuous readable track were selected purposively, four urban stretches from the Chipata run of June 16, 2026 and four trunk-road stretches between Chinsali and Chitambo, and every keyframe (875 in total) was annotated so that each distinct pothole received one identifier across all the frames in which it is visible. For overlay reading (G3), 300 crops of the overlay strip---26 from 2023--2024 YouTube uploads and 274 from raw footage, 183 by day and 91 by night, drawn at random within day and night strata---were transcribed by hand. Each crop was transcribed in the labelling tool by one of the four student annotators, 30 crops by two; every transcription that disagreed with the parser output, or with the other annotator, was adjudicated against the enlarged strip, as was one crop left unsaved.

\subsubsection{Detectors and Fine-Tuning}\label{sec:detectors}
Three publicly available detectors were evaluated zero-shot, that is, without any training on Zambian images: Samdutse/pothole-yolov8 \citep{samdutse2023potholeyolov8}, the model used by the live application; keremberke/yolov8s-pothole-segmentation \citep{keremberke2023potholeseg}, of which only the boxes were used; and dronefreak/rdd2022-yolov8s \citep{dronefreak2024rdd2022yolov8s}, trained on the Road Damage Dataset 2022 (RDD2022), a public dataset of road images from six countries annotated with four classes of damage \citep{arya2024rdd2022}, of which only the pothole class (D40) was used. All three were exported to ONNX with version 8.4.228 of the Ultralytics library \citep{jocher2023yolov8} (ONNX operator set 12) and run with the same inference code as the live application, whose decoder was checked against Ultralytics to within 0.1 pixels. The two smallest YOLO11 models \citep{jocher2024yolo11}, YOLO11n (nano) and YOLO11s (small), were fine-tuned on RDD2022 training images from India, the Czech Republic, Japan and the United States, restricted to the pothole class with 25\% of images without potholes, together with the local fine-tuning pool. The images were obtained from the dataset's Figshare release \citep{arya2022rdd2022figshare}, because the challenge's own download links refused access in December 2026. Fine-tuning was carried out in a documented notebook on a free graphics processing unit of the Kaggle platform \citep{kaggle2026}. Validation used 10\% of the public images and 20\% of the local pool; Zambian test frames were never used for training or model selection. The fine-tuned models were evaluated only on the test set and are not used by the live application.
Both models started from the YOLO11 weights pretrained on the Common Objects in Context (COCO) dataset \citep{lin2014microsoft} and were trained for up to 60 epochs, stopping early after 15 epochs without improvement, at an image size of 640 pixels with a batch size of 32, the default Ultralytics augmentation and a fixed seed; the weights with the best validation score, which Ultralytics bases on mean average precision, were exported to ONNX (operator set 12) and run with the same inference code as the other detectors. The public training data comprised 8,847 images (3,190 with 5,762 pothole boxes, and 5,657 without potholes), of which 884 were held out for validation. Two pairs of models were trained. Because the local pool was still being labelled, the first pair was trained on the public images only; on the held-out public images YOLO11n reached a mean average precision at an IoU of 0.5 (mAP50; Section~\ref{sec:measures}) of 0.49 and YOLO11s 0.51, after 61 and 106 minutes respectively on one NVIDIA T4 graphics processing unit. The second pair was trained on the public images together with the 596 usable frames of the local pool (Section~\ref{sec:evalset}), of which 477 were used for training and 119 for validation; the pool's \textit{ignore} regions were filled with grey, and its frames were reduced to 640 pixels wide, the training image size. On the combined validation images, both models of the second pair reached an mAP50 of 0.50, after 63 and 102 minutes.
Because the ONNX models take a fixed input of 640$\times$640 pixels, a 2,560-pixel-wide frame is reduced to a quarter of its resolution before detection. Higher-resolution inference was therefore also tested without retraining: the road part of each frame, from 45\% of its height down to the bottom, was cut into three overlapping tiles side by side (20\% overlap), each tile was letterboxed to 640 pixels, which shows a 2,560$\times$1,440 frame at about 0.65 of its resolution, and the tile detections were pooled with the full-frame detections and merged greedily by confidence at an IoU of 0.5.

Two simple rules for leaving out detections that are unlikely to be potholes were tested on the stored detections of all seven detectors. A detection was left out if the centre of its box lay below the row at which the vehicle's bonnet or dashboard begins, which was read from the median image of each trip, or if its box covered more than a tenth of the frame. Both rules were set from the images and from the check of published detections in Section~\ref{sec:res-network}, before any score was computed.

Two newer types of detector were added after the seven had been scored, to test whether the choice of detector explains the results. Grounding DINO \citep{liu2024grounding} finds objects named in a text prompt and was used zero-shot (the base model, at its default input size). Its prompt was chosen on the 596 local frames, never on test frames: ``pothole.'' reached an mAP50 of 0.082 there, against 0.009 and 0.031 for two longer descriptions. RF-DETR \citep{robinson2026rfdetr}, a real-time detection transformer, was fine-tuned in its small version from COCO weights on the same public and local images, with the same split and the same 640-pixel input as the second pair of YOLO11 models. The random resizing of training images that its library applies by default was switched off, so that the input sizes stayed comparable. It was trained once, with a learning rate of $10^{-4}$ and an effective batch size of 16, for up to 15 epochs; training stopped after 10, as validation had not improved for some epochs, and took 393 minutes on one NVIDIA T4. Both detectors were scored on the test frames once, with the code used for the others. They, and the models of the learning curve, were run on the images as first released, in which the areas that annotators had marked for anonymisation are also blurred (see the Ethics Statement); one of these areas covers an annotated pothole. The seven other detectors had been run before that step. The areas blurred in version~2 of the set were added after all detectors had been run, and none of them touches an annotated pothole. Leaving out the 20 test frames concerned does not change the findings: the mAP50 of RF-DETR is then 0.058 and that of the default detector 0.029.

Whether more local frames would help was examined with a learning curve. The YOLO11n and YOLO11s models trained on public images only were trained further on tiles cut from the local frames at the scale used for tiled inference, with 25, 50, 75 and 100\% of the 477 training frames (119 to 477 frames; 16 to 88 potholes). Smaller shares were nested in larger ones, frames with and without potholes were drawn separately, and each share was repeated with three seeds, which gave 24 models. The 119 validation frames were those used before. The primary measure, fixed before training, was the mAP50 on the test frames with tiles only.

\subsubsection{Photo Checks and a Filter for False Detections}\label{sec:photomethod}
The test frames show how often a box matches an annotated pothole, but not what a visitor to the published map sees. The corresponding author therefore judged the close-up crops of 900 detections picked at random from those shown on the map, in three samples (300, 450 and 150). Each crop was judged as road damage (a pothole, a broken road edge or a broken road surface), a repaired patch in good condition, no damage or another vehicle, or unclear; the confidence, the trip and the reason for the choice of crop were not shown. The crops judged as damage in the first two samples were looked at a second time to separate repaired patches. To measure consistency, 50 crops were judged twice.

These judgements were also used to train a small filter that runs after detection. Each crop, without its drawn box, and a tighter view of the box were described by the published DINOv2 image model \citep{oquab2024dinov2}, used without further training, and a logistic regression separated damage and patches from false detections; unclear crops were not used for training. The cut-off was set so that about 2\% of the real training detections would be hidden. The filter was tested in two ways. First, on the judged crops themselves: each trip in turn was left out of training for the first 750, and the last 150 were judged after the filter had been fixed. Secondly, on the default detector's detections on the test frames, with the eight survey runs that share trips with those frames left out of training (357 training crops from 18 runs). The test frames had been scored with earlier versions of the filter before this second test was set up, so it is reported as exploratory.

\subsubsection{Positioning Potholes from Their Boxes}\label{sec:groundpos}
The pipeline gives every detection the position of the vehicle. An alternative was therefore evaluated in which each pothole is positioned from its box, using a flat-road model of the kind that underlies inverse perspective mapping \citep{bertozzi1998gold}. For a camera without roll, a point on the road that appears in column $u$ and row $v$ of the frame lies at a distance $Z$ ahead of the camera and $X$ to its right:
\begin{equation}\label{eq:ground}
Z = \frac{K}{v - v_0}, \qquad X = \frac{Z\,(u - u_0)}{f}, \qquad K = f h,
\end{equation}
where $v_0$ is the row of the horizon, $u_0$ the column of the direction of travel, $f$ the focal length in pixels and $h$ the height of the camera. The bottom centre of the box was taken as the point at which the pothole meets the road.

No calibration target was available, so the parameters were estimated from the footage itself, building on earlier work that calibrates dashcams from their own video \citep{chawla2020practical}; the scale comes here from the speed burned into the frame. Texture on the road was tracked over six consecutive frames in 83 instants at a steady speed of at least 25~km/h. The point from which the motion spreads gives $u_0$ and $v_0$, and a road point that moves from row $v_1$ to row $v_2$ while the vehicle advances by $d$ metres, known from the overlay speed, gives $K = d / \left((v_1-v_0)^{-1} - (v_2-v_0)^{-1}\right)$. The focal length was estimated from seven bends, as the sideways shift of the view near the horizon divided by the change of bearing between overlay positions. Every instant used for calibration lay outside the G2 stretches.

The position of the vehicle was read from the overlay of every keyframe and smoothed by a linear fit over five seconds, which also gave its heading. Four versions of merging were compared: (A)~by the position of the vehicle, as in the pipeline; (B)~as~A, with the added rule that two boxes in the same keyframe are never merged, since they are necessarily different potholes; (C)~by the position of the box; and (D)~as~C, with the same-keyframe rule. The merge radius was chosen for each stretch on the other stretches, so that no stretch influenced its own radius. The versions, the measures and the choice of radius were fixed before scoring; a baseline without any merging was added afterwards.

\subsubsection{Evaluation Measures}\label{sec:measures}
Detectors were evaluated on the reviewed test frames using mean average precision at an IoU of 0.5 (mAP50) and averaged over IoU thresholds from 0.5 to 0.95 (mAP50-95), computed with the COCO evaluation tools \citep{lin2014microsoft} with \textit{ignore} boxes treated as crowd regions, so that a detection on one of them counts neither for nor against a detector. Average precision summarises the precision of a detector over all levels of recall, where precision is the share of detections that match an annotated pothole and recall the share of annotated potholes that are detected. Precision and recall were reported at the application's operating threshold of 0.4 and at the threshold that maximises the F1 score, the harmonic mean of the two, the latter marked as tuned on the test set. Results were broken down by region, light condition and road class. For the two newer detectors, 95\% intervals were obtained from 2,000 bootstrap resamples of whole test frames, and differences between detectors were computed on the same resamples. Agreement between annotators on the overlap frames was measured with box-level F1 at an IoU of 0.5 and with Cohen's $\kappa$ \citep{cohen1960coefficient}, which corrects agreement for chance, on whether a frame contains a pothole.

Overlay reading was evaluated against G3 using field-level exact-match accuracy for speed, latitude, longitude, date and time, comparing raw Tesseract output, the error-correcting parser, and the parser followed by the filters. A raw-output field was counted as correct if its exact overlay string (for example ``S13.660447'') appeared in the text of a single Tesseract pass, and a parsed field if it equalled the overlay value. Because the filters judge each position against neighbouring keyframes, they were evaluated on a stratified random subsample of 100 raw crops (67 by day and 33 by night; seed 20261213): the strips of the keyframes up to 20~s before and after each crop were read from the same clip, and the outlier, digit-flip, interpolation and clock passes were applied as in the pipeline. The clock offset was taken as the median over the 41-keyframe window rather than over the whole clip. Unique-pothole association was evaluated against G2 using the error in the number of unique potholes per stretch, the duplicate rate and the number of neighbouring potholes wrongly merged. Because missed and wrong merges cancel out in a count, the grouping of boxes into potholes was also scored with B-cubed precision, recall and F1 \citep{bagga1998entity}, which average over the boxes the share of a box's group that shows the same pothole (precision) and the share of the pothole's boxes that are in its group (recall). Intervals for differences in F1 were obtained by a paired bootstrap over blocks of ten keyframes. Throughput was measured on the CPU of the same computer, with one and four threads, as multiples of real time.
Turnaround was defined as the time from the end of a drive to the publication of its potholes on the Road Condition Monitor. It was approximated by the processing time of each survey run on the computer described in Section~\ref{sec:architecture}, expressed as a multiple of the duration of the footage. Processing time was taken as the sum of the processing times of the clips of a run, which excludes start-up, pauses and restarts, so that runs that were interrupted and resumed are timed in the same way as runs that were not; the time taken to copy the footage from the memory card and to upload the results to the server was not measured.
Cost per kilometre was estimated in two forms from the purchase records of the equipment and the fuel receipts of one trip. For footage recorded on drives that are made anyway, the only cost is the equipment, spread over the kilometres recorded with it so far; fuel is not counted, as the drive would have been made without the dashcam. For a drive made only to survey, the fuel cost per kilometre was added. The computer was reported separately, as it is a general work machine, and staff time was not costed. Prices paid in US dollars (USD) were converted at ZMW~22.21 to the dollar, the rate implied by the purchase of the computer on January 6, 2026.

\subsection{Ethical Considerations}\label{sec:ethics-method}
The interviews were conducted under ethical clearance from the Humanities and Social Sciences Research Ethics Committee of The University of Zambia (HSSREC 2024-AUG-029), after introductory and inquiry letters to both organisations; participants are identified by role only. The footage was recorded on public roads from the corresponding author's own vehicle. Faces and number plates were blurred in the frames of the evaluation set before they left the authors' machines, and those missed at that stage were blurred later. The Road Condition Monitor publishes close-up crops around the detections, but no full frames or video. The photographs of the RDA survey vehicle were taken during the agreed visit, with number plates blurred and bystanders cropped out. Further details are given in the Ethics Statement.

\section{Results}\label{sec:results}
\subsection{Requirements from Zambian Road Authorities}\label{sec:res-requirements}
Five themes were identified from the interviews, each of them supported by participants from both authorities (Table~\ref{tab:themes}): inspection is manual and visual; survey resources are scarce and fragile; records are fragmented and turnaround is slow; the public is already a source of reports; and both authorities are receptive to automatic detection.

\begin{table}[!htbp]
\centering
\caption{Themes identified from the interviews with the Lusaka City Council (LCC) and the Road Development Agency (RDA).}
\label{tab:themes}
\small
\begin{tabularx}{\textwidth}{lXl}
\toprule
ID & Theme & Participants \\
\midrule
T1 & Inspection is manual and visual & LCC-P1, RDA-P2, RDA-P3 \\
T2 & Scarce and fragile survey resources & LCC-P1, RDA-P1, RDA-P3 \\
T3 & Fragmented records and slow turnaround & LCC-P1, RDA-P1, RDA-P3 \\
T4 & The public as a source of reports & LCC-P1, RDA-P1 to P3 \\
T5 & Receptiveness and stated requirements & LCC-P1, RDA-P3 \\
\bottomrule
\end{tabularx}
\end{table}

\paragraph{Inspection is manual and visual (T1)} Both authorities find potholes by driving the roads and looking. The LCC visits busy and sensitive roads about once a week, with teams of 10 to 20 engineers and technicians: ``We use visual inspections, there are no other techniques used apart from manually visiting the areas'' [LCC-P1]. At the RDA, maintenance inspections of the core roads are also visual and take place monthly, while network-level surveys use the survey vehicles. Even there, detection is manual: ``The camera just captures the image and doesn't automatically detect a pothole or defect'' [RDA-P3]; two technicians flag defects on a monitor during the survey. Both authorities also delegate monitoring to contractors, in about 26 zones in the case of the LCC.

\paragraph{Scarce and fragile survey resources (T2)} Vehicles, fuel and funding limit how often roads are inspected: ``Not enough vehicles to go on site and fuel as well is a challenge'' [LCC-P1]. The RDA's two survey vehicles, one for paved and one for gravel roads, are stationed in Lusaka and serve the whole country, so survey teams must travel and camp; planned additional vehicles had been delayed by limited resources. The equipment is fragile, and drive failures have forced the RDA to ``redo the entire survey process'' [RDA-P3]. More importantly, maintenance funding does not keep pace with deterioration: ``the potholes are developing but the funding that comes don't match'' [RDA-P1].

\paragraph{Fragmented records and slow turnaround (T3)} At the LCC, findings are kept in superintendents' record books and on the site engineer's laptop, and a stolen laptop means lost records: ``There is no dedicated information system that can keep information for future use'' [LCC-P1]. At the RDA, survey data are held on servers and in an electronic library, but the location and size of each pothole are only determined after the survey: ``We depend on the post-survey analysis to determine the location and diameter of the potholes'' [RDA-P3]. The same participant added that the system ``lacks real-time updates and does not have an interactive web mapping tool''.

\paragraph{The public as a source of reports (T4)} Both authorities already receive reports from members of the public: ``Sometimes we may not see the defects, we get help from other people at times'' [LCC-P1]. The RDA receives reports through Facebook and through ROSMA, and the participants cited a mapping tool in Namibia and South Africa's public reporting platform as regional precedents. The LCC participant welcomed public uploads of dashcam footage.

\paragraph{Receptiveness and stated requirements (T5)} Both authorities welcomed automatic detection from vehicle-mounted dashcams; the LCC participant described it as potentially ``of very good help for the council and the country at large'' [LCC-P1] and asked that ``time and date can be included'' with each detection. The RDA participant also asked for automatic checking of lane widths against the Southern African Development Community standard of 3.5~m, which is outside the scope of this study.

The participants' comments, in part, explain the design choices outlined in Section~\ref{sec:pipeline}. Nine requirements were derived from the themes, and each was matched with the part of the pipeline that responds to it (Table~\ref{tab:requirements}). Three of them are met only in part: detections appear on the map after processing rather than in real time (R4), only staff can upload footage (R7), and the size of each pothole is not estimated (R8).

\begin{table}[!htbp]
\centering
\caption{Requirements derived from the themes and the pipeline's response.}
\label{tab:requirements}
\small
\begin{tabularx}{\textwidth}{lXlX}
\toprule
ID & Requirement & Themes & Pipeline response \\
\midrule
R1 & Detect potholes automatically in footage from ordinary vehicles & T1, T2, T5 & YOLO detector on dashcam keyframes \\
R2 & Geolocate each detection without dedicated survey equipment & T2, T5 & OCR of the burned-in overlay with parser and filters \\
R3 & Record the date and time of each detection & T5 & Overlay time, repaired from the video clock \\
R4 & Show detections on an interactive web map soon after a drive & T3, T5 & Road Condition Monitor (not real time) \\
R5 & Keep records centrally rather than on laptops or in books & T3 & Central database on the DataLab server, backed up nightly \\
R6 & Run on low-cost hardware within existing inspection drives & T2 & Consumer dashcam and commodity computer \\
R7 & Accept footage from other parties, including the public & T1, T4 & Staff uploads only (partly met) \\
R8 & Report unique potholes with their locations & T3 & Merging within 15~m (size not estimated) \\
R9 & Attribute each defect to the area responsible for it & T1 & Province, district, constituency and ward \\
\bottomrule
\end{tabularx}
\end{table}

\subsection{Geotagging from Burned-In Overlays}\label{sec:res-geotagging}
All 300 overlay crops of G3 were transcribed. The annotators agreed on all five fields in 20 of the 30 doubly transcribed crops, and 95.6\% of their field values (1,531 of 1,602) matched the adjudicated values; the usual errors were mistyped or dropped digits, the wrong month and, in two crops, values carried over from another crop. Six of the 26 YouTube crops carried no overlay, and one raw crop showed the date and time but no position, so accuracy is reported on 293 crops with a position and 294 with a date and time.

As outlined in Table~\ref{tab:g3}, the error-correcting parser recovered the fields far more often than raw Tesseract output. Raw output contained the exact latitude and longitude strings in fewer than half of the crops, mostly because the decimal point or a hemisphere letter was misread, whereas the parser recovered 97.6\% of latitudes and 93.9\% of longitudes, and 96.6 to 97.3\% of speeds, dates and times. Night crops were read at least as well as day crops, as the white overlay text stands out against a dark scene. Of the 293 positions, the parser returned 276 correct to within 1~m (two YouTube longitudes lost their sixth decimal), none for 3, and a wrong one for 14, wrong by 48~m to 723~km. Most wrong positions came from one misread digit of the longitude: in four crops from the Chipata run of June 16, 2026, a 5 was read as a 9 in the second decimal place, about 4.3~km to the east, and one latitude read as 8.87$^\circ$ instead of 15.37$^\circ$ still fell inside Zambia.

\begin{table}[!htbp]
\centering
\caption{Field-level exact-match accuracy (\%) of overlay reading against G3. Raw: the exact overlay string occurs in one Tesseract pass. Parser and filters are scored on the same 100 subsampled raw crops; with the filters, time is shown exact and, in brackets, within 1~s.}
\label{tab:g3}
\resizebox{\textwidth}{!}{%
\begin{tabular}{llrrrrrr}
\toprule
Method & Source & Crops & Speed & Latitude & Longitude & Date & Time \\
\midrule
Raw Tesseract & Raw, day & 183 & 88.5 & 46.7 & 48.9 & 95.6 & 91.8 \\
 & Raw, night & 91 & 92.3 & 51.6 & 49.5 & 98.9 & 97.8 \\
 & YouTube 2023--2024 & 20 & 90.0 & 45.0 & 25.0 & 85.0 & 80.0 \\
 & All & 294 & 89.8 & 48.1 & 47.4 & 95.9 & 92.9 \\
\midrule
Parser & Raw, day & 183 & 96.7 & 96.7 & 91.8 & 96.2 & 96.7 \\
 & Raw, night & 91 & 97.8 & 98.9 & 98.9 & 98.9 & 98.9 \\
 & YouTube 2023--2024 & 20 & 100.0 & 100.0 & 90.0 & 90.0 & 90.0 \\
 & All & 294 & 97.3 & 97.6 & 93.9 & 96.6 & 96.9 \\
\midrule
Parser & Subsample & 100 & 96.0 & 97.0 & 94.0 & 97.0 & 98.0 \\
Parser + filters & Subsample & 100 & 95.0 & 96.0 & 92.0 & 98.0 & 58.0 (98.0) \\
\bottomrule
\end{tabular}}
\end{table}

On the 100 subsampled crops, the filters changed little (Table~\ref{tab:g3}). They rejected three positions as outliers: one wrong by 723~km, which was replaced by an interpolated position within 1~m of the overlay value; one wrong by 11.7~km; and one that was correct. The last two lay more than 10~s from the next good fix and were therefore dropped rather than interpolated. The filters also interpolated one unread position to within 16~m of the overlay value. Four wrong positions, between 0.4 and 4.8~km out, passed the filters. All four came from the Chipata run of June 16, 2026, and in the two windows inspected most of the surrounding keyframes carried the same misreading, so that the neighbours' median carried the same error. The clock pass gave a time within 1~s of the overlay for 98 of the 100 crops but the exact second for only 58, because it adds a median offset to the video time and truncates the result, which loses up to one second.
On the survey runs themselves, the share of keyframes positioned from the overlay varied from run to run (Section~\ref{sec:res-network}). Of the twenty-six published runs, the Chitambo to Lusaka run was positioned almost completely (99.8\% of keyframes, 99.9\% with interpolation), whereas the Lusaka run of July 10 and 13, 2026 had the lowest share: 77.2\% of its keyframes were positioned from the overlay, 78.4\% with interpolation, and 21.6\% were skipped, because on many of the July 10 frames the dashcam recorded the date and time but no position. This is a limitation of the recording rather than of the pipeline, and all 46 of the run's merged detections have a position. The Chipata run of June 16, 2026, the run on which G3 found the systematic longitude misreadings, had the next lowest share: 78.7\% of its keyframes were positioned from the overlay, 86.1\% with interpolation, and 13.9\% were skipped. The other runs lay in between, at 83.5 to 99.2\% before interpolation and, where interpolation was recorded, 87.2 to 99.8\% after it. The lowest of these, 86.7\% before interpolation on the Lusaka run of June 20 to 26, 2026, reflects GPS cold starts: after the vehicle had been parked, the dashcam recorded for some minutes before its receiver had a position fix. On the Lusaka to Livingstone run of July 14, 2026, the first fix came about 12 minutes into the trip, so none of the 600 keyframes of the first clip could be positioned, and that clip took 1,216~s to process, against about 250~s for a ten-minute clip once a position was available, because the overlay reader retries every keyframe whose position it cannot read. On the five trips of the network-scale run, 95.2\% of keyframes were positioned from the overlay and 97.1\% with interpolation, and 2.9\% were skipped. The application did not log how many positions the outlier and digit-flip passes rejected or corrected on each run, so their effect at run level is known only from the subsample in Table~\ref{tab:g3}.

\subsection{Detector Transfer to Zambian Roads}\label{sec:res-detectors}
All 1,290 labelling assignments of the test split, one for each of its 1,173 frames and a second for 117 of them, were completed: 1,288 by the four student annotators, at a mean of 22 to 56~s per frame depending on the annotator, and two unfinished frames, reassigned after the deadline, by the corresponding author. Annotators differed markedly in how often they marked potholes: the number of pothole boxes per annotator ranged from 15 to 87 for batches of about 320 frames, and the share of frames tagged unusable from under 1\% to 10\%. Agreement on the 108 overlap frames labelled by two annotators was low: the annotators agreed on whether a frame contained a pothole in 91\% of frames, but Cohen's $\kappa$ was 0.33, and of the 14 and 20 pothole boxes drawn by the first and second annotators only one pair matched at an IoU of 0.5 (box F1 0.06). Pothole boxes on these roads are small and often partly visible, so the adjudicated labels, rather than any single annotator's, are used as ground truth.
The corresponding author reviewed all 282 frames of the adjudication set (Section~\ref{sec:evalset}). Of the 163 pothole boxes that the annotators had drawn on the 132 boxed or disputed frames, 141 were kept, matching an adjudicated box at an IoU of 0.5, and 64 of the 202 adjudicated pothole boxes had no counterpart among the annotators' boxes. In 6 of the 150 sampled empty frames the review found a pothole that the annotator had missed (4.0\%; 95\% Wilson score interval 1.8--8.5\%, \citealp{wilson1927probable}), which suggests that about 36 (16 to 75) of the 891 unreviewed empty frames also contain one; detections of such potholes are counted as false positives, so precision is slightly understated. After review, 48 test frames were tagged unusable, and the final ground truth comprised 1,124 usable frames, of which 90 contained 202 pothole boxes, with 72 \textit{ignore} regions. A later check found that one of these boxes lay on a car door handle rather than a pothole; it was removed, leaving 201 pothole boxes in 89 frames. These 1,124 frames form the released test set. Potholes were unevenly spread: 116 lay in the 286 frames from the Muchinga corridor, 52 in the 243 from Eastern Province and 33 in the 595 from Lusaka; by road class, 89 lay on tarred roads outside towns, 63 on gravel or earth roads and 44 on tarred roads inside towns.

\begin{figure}[!tbp]
\centering
\includegraphics[trim=-6 -4 -6 -4,width=0.78\textwidth]{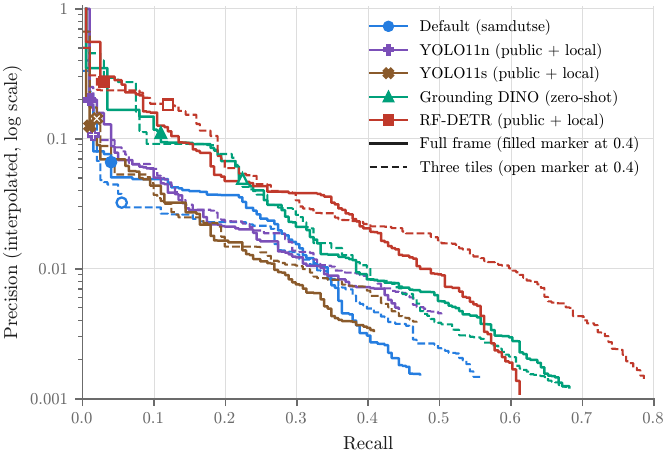}
\caption{Precision--recall curves on the 1,124 adjudicated test frames (IoU 0.5; \textit{ignore} regions treated as crowd) of the default detector, the YOLO11 models trained with local frames, Grounding DINO and RF-DETR, on the full frame (solid) and with three tiles (dashed); precision is interpolated and shown on a logarithmic scale. Markers show the application's operating threshold of 0.4 (filled: full frame; open: tiles). The other four detectors scored lower and are given in Table~\ref{tab:detectors}.}
\label{fig:prcurves}
\end{figure}

As outlined in Table~\ref{tab:detectors}, none of the detectors transferred well. Of the three public pothole detectors, the default detector scored highest, with an mAP50 of 0.024; at the application's threshold of 0.4 it found 4\% of the potholes at a precision of 0.07, and at its best-F1 threshold, tuned on the test set, 12\% at a precision of 0.05. The two other public models scored essentially zero. The YOLO11n and YOLO11s models fine-tuned on public images, which reached 0.49 and 0.51 on held-out public images, reached an mAP50 of only 0.013 and 0.015 and recalled 1\% of the potholes at 0.4. None of these seven models found any pothole at 0.4 on gravel or earth roads, at night or at dusk; the best scores were on tarred roads outside towns and in the Muchinga corridor (default detector mAP50 0.056 and 0.071). A likely reason for the low scores is object size: the median pothole measured about 22 pixels on a side once a frame was scaled to the 640-pixel model input, and 73\% measured under 32 pixels, whereas RDD2022 images are taken closer to the road surface.
Choosing a different confidence threshold would not solve the problem: beyond a recall of 0.1, none of the seven exceeded a precision of 0.06 at any threshold, and their operating points at 0.4 all lie at a recall of 0.055 or less (Figure~\ref{fig:prcurves}). Among them, the default detector reached the highest recall, 0.47 without tiles and 0.56 with them, but only at a precision of about 0.002.

The two newer detectors did better, but not well enough. Grounding DINO, which was given nothing but the word ``pothole'', reached an mAP50 of 0.046 (95\% interval 0.022 to 0.083), and RF-DETR 0.057 (0.027 to 0.099), against 0.024 (0.010 to 0.049) for the default detector. At the threshold of 0.4 with tiles, RF-DETR found 24 of the 201 potholes at a precision of 0.18, and Grounding DINO 45 at a precision of 0.05; the default detector found eight at 0.07 on the full frame. RF-DETR could also find the most potholes at any threshold, 79\% with tiles, including 74\% of those under 16 pixels. As Figure~\ref{fig:prcurves} shows, however, the advantage is lost beyond a recall of about 0.2, where every detector's precision falls below 0.08. The gain was uneven as well: it came mainly from the Muchinga corridor, where the mAP50 was 0.127 for Grounding DINO and 0.110 for RF-DETR on the full frame, against 0.005 and 0.009 on the Lusaka frames. With only 201 potholes, moreover, the intervals are wide. The difference between RF-DETR and the default detector (0.033; $-0.007$ to 0.076) could still be due to chance, whereas its advantage over YOLO11s trained on the same images (0.036; 0.011 to 0.073) and over YOLO11n when both use tiles (0.031; 0.005 to 0.068) is clearer.

Leaving out boxes on the bonnet and very large boxes helped a little. The rules would have hidden one of the 201 annotated potholes, removed no correct detection at the threshold of 0.4 from any detector, and raised the mAP50 of the YOLO11n model fine-tuned with local frames from 0.025 to 0.030. With tiles, this model's detections at 0.4 fell from 29 to 20 and its precision rose from 0.11 to 0.16. The default detector on the full frame was unchanged at 0.4, so the rules remove obvious errors but do not address the main ones.

Adjudication reduced anchoring, the tendency of annotators to keep the boxes suggested to them, but did not remove it. Of the 201 adjudicated boxes, 28 (14\%) trace back to a pre-label of the default detector that an annotator had kept, against 23\% (38 of 163) of the boxes that the annotators had drawn on the test frames. At its best-F1 threshold the default detector recalled 50\% of these 28 boxes but only 6\% of the other 173, no more than the fine-tuned models on the same boxes (5--6\% with or without tiles). The default detector's lead in Table~\ref{tab:detectors} therefore rests largely on potholes that it had itself suggested to the annotators.

\begin{table}[!htbp]
\centering
\caption{Detector results on the 1,124 adjudicated test frames (201 pothole boxes), on the full frame and with three tiles over the road part of the frame. YOLO11 and RF-DETR models were fine-tuned on public images only (public) or on public images and the local pool (public + local); Grounding DINO was used zero-shot with the prompt ``pothole.''. P and R are precision and recall; the best-F1 threshold is tuned on the test set.}
\label{tab:detectors}
\footnotesize
\setlength{\tabcolsep}{3.5pt}
\resizebox{\textwidth}{!}{%
\begin{tabular}{llrrrrrrrr}
\toprule
 & & \multicolumn{2}{c}{At 0.4} & \multicolumn{4}{c}{At best F1} & & \\
\cmidrule(lr){3-4}\cmidrule(lr){5-8}
Detector & Input & P & R & Thr. & P & R & F1 & mAP50 & mAP50-95 \\
\midrule
Default (Samdutse) & Full frame & 0.066 & 0.040 & 0.21 & 0.049 & 0.119 & 0.069 & 0.024 & 0.016 \\
 & Tiles & 0.032 & 0.055 & 0.45 & 0.044 & 0.050 & 0.047 & 0.015 & 0.007 \\
keremberke & Full frame & 0.000 & 0.000 & -- & 0.000 & 0.000 & 0.000 & 0.000 & 0.000 \\
 & Tiles & 0.000 & 0.000 & 0.29 & 0.001 & 0.005 & 0.001 & 0.000 & 0.000 \\
RDD2022 YOLOv8s & Full frame & 0.000 & 0.000 & 0.00 & 0.002 & 0.020 & 0.004 & 0.000 & 0.000 \\
 & Tiles & 0.000 & 0.000 & 0.08 & 0.014 & 0.020 & 0.016 & 0.001 & 0.000 \\
YOLO11n (public) & Full frame & 0.091 & 0.005 & 0.08 & 0.067 & 0.065 & 0.066 & 0.013 & 0.003 \\
 & Tiles & 0.077 & 0.015 & 0.22 & 0.094 & 0.075 & 0.083 & 0.016 & 0.004 \\
YOLO11s (public) & Full frame & 0.222 & 0.010 & 0.09 & 0.069 & 0.050 & 0.058 & 0.015 & 0.004 \\
 & Tiles & 0.083 & 0.010 & 0.15 & 0.076 & 0.065 & 0.070 & 0.016 & 0.004 \\
YOLO11n (public + local) & Full frame & 0.200 & 0.010 & 0.05 & 0.058 & 0.100 & 0.073 & 0.025 & 0.006 \\
 & Tiles & 0.107 & 0.015 & 0.12 & 0.064 & 0.095 & 0.076 & 0.021 & 0.005 \\
YOLO11s (public + local) & Full frame & 0.125 & 0.010 & 0.07 & 0.055 & 0.080 & 0.065 & 0.021 & 0.005 \\
 & Tiles & 0.143 & 0.020 & 0.10 & 0.052 & 0.090 & 0.066 & 0.019 & 0.004 \\
\midrule
Grounding DINO & Full frame & 0.111 & 0.109 & 0.36 & 0.089 & 0.179 & 0.119 & 0.046 & 0.014 \\
 & Tiles & 0.049 & 0.224 & 0.45 & 0.088 & 0.184 & 0.119 & 0.046 & 0.011 \\
RF-DETR (public + local) & Full frame & 0.273 & 0.030 & 0.16 & 0.158 & 0.104 & 0.126 & 0.057 & 0.017 \\
 & Tiles & 0.183 & 0.119 & 0.31 & 0.153 & 0.159 & 0.156 & 0.052 & 0.017 \\
\bottomrule
\end{tabular}}
\end{table}

\begin{figure}[!tbp]
\centering
\includegraphics[width=\textwidth]{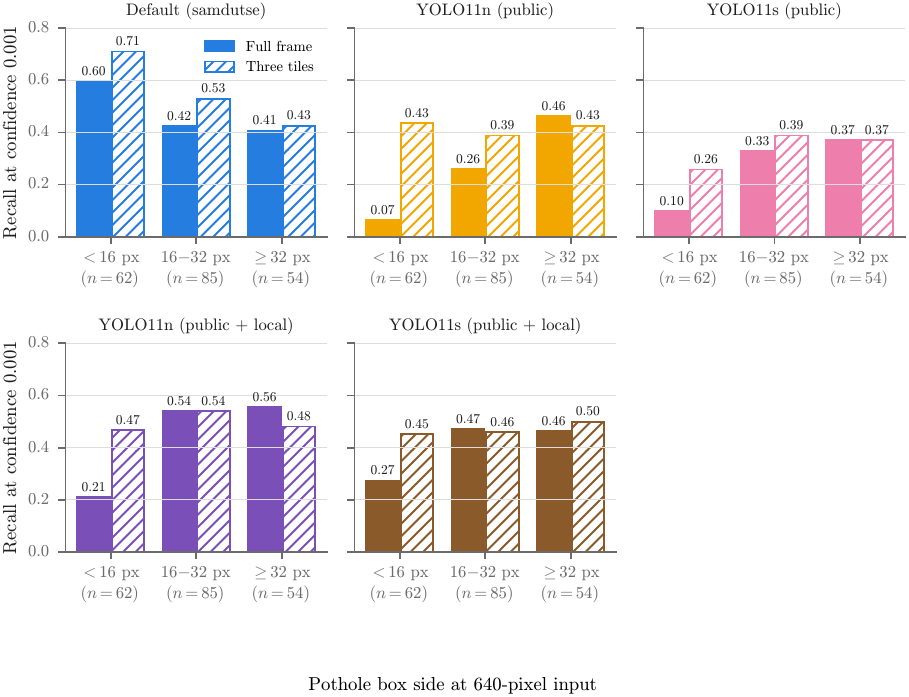}
\caption{Attainable recall, at a confidence floor of 0.001, by the side of the pothole box once a frame is scaled to the 640-pixel model input, on the full frame and with three tiles, for the default detector and the YOLO11 models fine-tuned on public images only and on public images and the local pool; $n$ is the number of adjudicated pothole boxes in each size band.}
\label{fig:recallsize}
\end{figure}

Tiled inference made small potholes reachable but did not make the detectors usable. As shown in Figure~\ref{fig:recallsize}, over all confidence thresholds, the share of potholes that YOLO11n fine-tuned on public images could find rose from 0.25 to 0.41 with tiles, and for potholes under 16 pixels at the 640-pixel input from 0.06 to 0.43; for the default detector it rose from 0.47 to 0.56. At the application's threshold of 0.4, however, recall was at most 0.055 for any of the seven models, and mAP50 barely changed (fine-tuned models 0.016 with tiles against 0.013 and 0.015 without) or fell (default detector 0.015 against 0.024), because the tiles added many more false positives than true ones. Low resolution is therefore only part of the problem: the detectors also lack examples of Zambian road surfaces.

Adding the local pool to the training data raised the fine-tuned models' scores, but not to a usable level. Trained on the public images and the 596 local frames, YOLO11n reached an mAP50 of 0.025, marginally above the default detector's 0.024 and almost twice its 0.013 without the pool, and YOLO11s 0.021 against 0.015; at its best-F1 threshold, YOLO11n recalled 10\% of the potholes at a precision of 0.06 (F1 0.073, against 0.069 for the default detector). At the application's threshold of 0.4, however, both models still recalled only 1 to 2\% of the potholes. The pool mainly raised the share of potholes that the models could find at some threshold (Figure~\ref{fig:recallsize}): for YOLO11n from 0.25 to 0.44 on the full frame and from 0.41 to 0.50 with tiles, with the largest gain for potholes of 16 to 32 pixels (0.26 to 0.54). Tiles still added recall for the smallest potholes but lowered mAP50 (0.021 against 0.025).

\begin{figure}[!tbp]
\centering
\includegraphics[trim=-6 -4 -6 -4,width=0.88\textwidth]{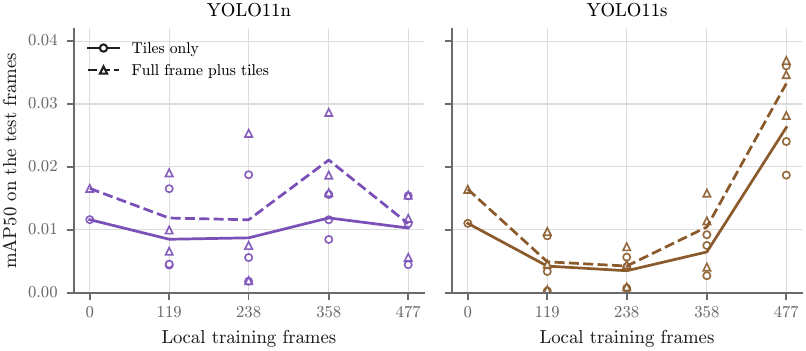}
\caption{Learning curves over the local training frames: mAP50 on the 1,124 test frames of the YOLO11n and YOLO11s models trained on public images and then on tiles cut from 0 to 477 local frames. Lines join the means of three seeds; markers show the single models. At 477 frames the three models share the same frames, so their spread reflects training alone.}
\label{fig:learningcurve}
\end{figure}

Training on tiles gave a gain only for the larger model, and only with all of the local frames (Figure~\ref{fig:learningcurve}). For YOLO11n the mean mAP50 with tiles only stayed between 0.008 and 0.012 at every share, no better than the 0.012 without local frames. For YOLO11s it fell from 0.011 to between 0.004 and 0.006 with 25 to 75\% of the frames and rose to 0.026 (0.019 to 0.036 over the three seeds) with all 477; with the full frame added it reached 0.033. The curve has therefore not levelled off, but a rise at a single point, reached with 88 potholes, does not show how much more labelling would bring. At 0.4, no model of the curve recalled more than 1.5\% of the potholes.

The live application keeps the default detector. On the full frame at the operating threshold of 0.4, it recalled 4.0\% of the test potholes at a precision of 0.066, whereas the four fine-tuned YOLO11 models recalled 0.5 to 1.0\%, one or two potholes, at precisions of 0.09 to 0.22 that rest on a handful of detections. By mAP50 the fine-tuned models scored 0.013 to 0.025 against the default detector's 0.024, and at their best-F1 thresholds, tuned on the test set, 0.058 to 0.073 against 0.069 on the full frame. Since part of the default detector's lead comes from potholes that it had pre-labelled, these results do not show it to be better either: none of the seven was clearly better at the operating point, and none was accurate enough on Zambian roads. A newer YOLO version alone is therefore no reason to replace the detector, and replacing it would have meant reprocessing all 161.81~hours of published footage, about 133~hours of computer time, for no demonstrated gain. RF-DETR is the first candidate to succeed it: with tiles it found three times as many potholes at more than twice the precision. It was trained only once, however, still missed 88\% of the potholes at 0.4, and has not been timed on a computer without a graphics processing unit. A model fine-tuned on more local footage therefore remains the most likely route to a usable detector and can be applied to footage recorded from then on.

\begin{figure}[!tbp]
\centering
\includegraphics[width=\textwidth]{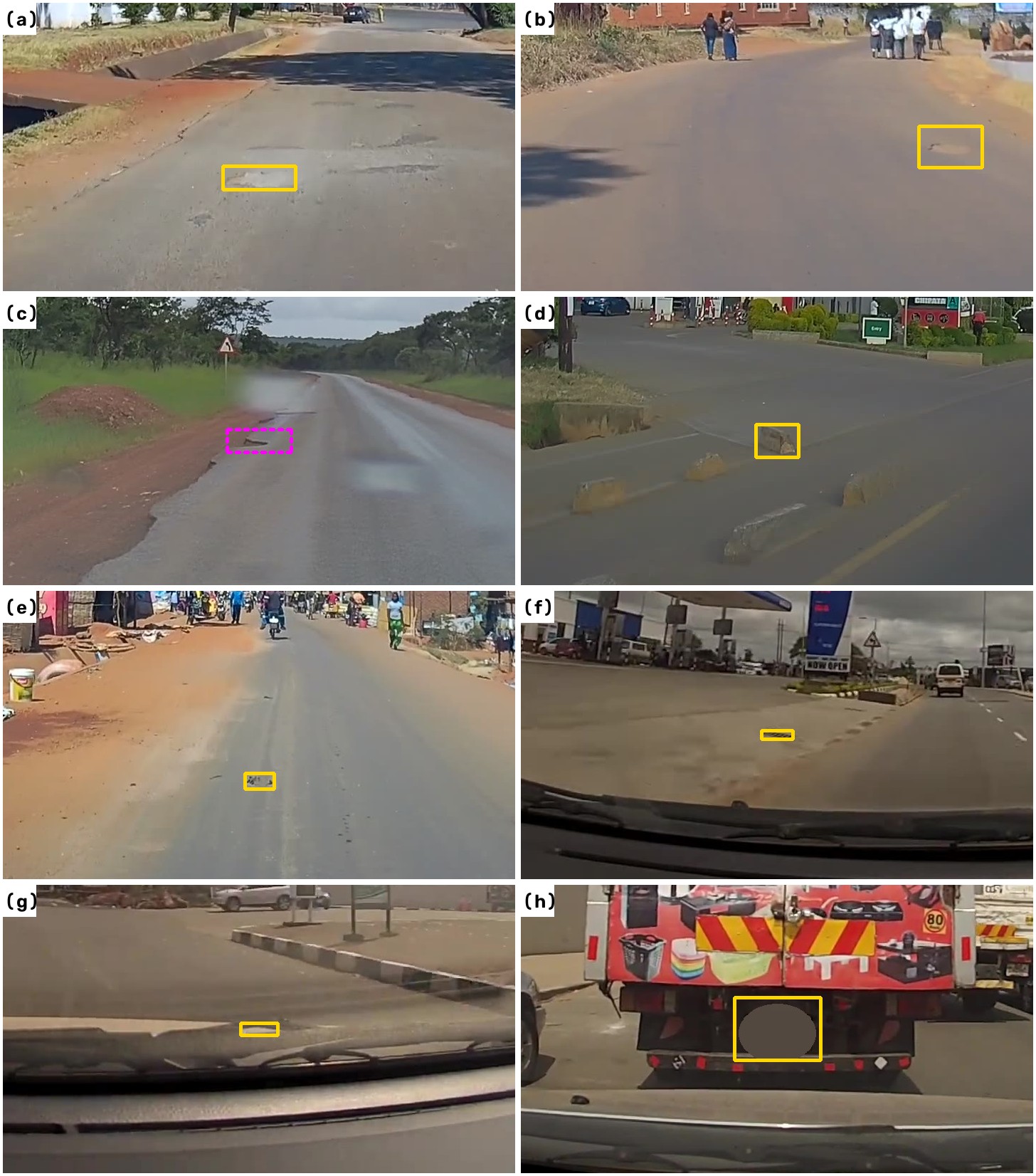}
\caption{Example detections on blurred test frames (crops of 720 by 405 pixels from 1080p frames). Solid boxes are detections; the dashed box is an annotator's pothole that no detector found. (a) A pothole found by the default detector with tiles; (b) a pothole located by the fine-tuned YOLO11s, with a box too loose to match the adjudicated label at an IoU of 0.5; (c) a small pothole at the carriageway edge missed by all four configurations (default detector and YOLO11s, with and without tiles); (d)--(h) false positives of the default detector with tiles: a divider block, debris, a dark patch near a fuel station, the bonnet reflection and a blurred number plate.}
\label{fig:examples}
\end{figure}

Inspecting individual detections on the blurred test frames helps to explain these scores. The detectors found potholes of moderate size on worn urban tarmac (Figure~\ref{fig:examples}(a)), or placed a box on them that was too loose to count as a match (Figure~\ref{fig:examples}(b)), but missed small potholes at the edge of the carriageway that the annotators had marked (Figure~\ref{fig:examples}(c)), and fired on objects that the labelling guide explicitly excludes: concrete divider blocks (Figure~\ref{fig:examples}(d)), debris and dark patches on the road surface (Figure~\ref{fig:examples}(e) and~(f)) and the reflection of the bonnet in the windscreen (Figure~\ref{fig:examples}(g)). The default detector also fired on the grey patches that anonymisation placed over number plates (Figure~\ref{fig:examples}(h)), so blurring can itself add false positives; on the released frames such detections are counted as errors like any other.

\subsection{Unique Pothole Inventory}\label{sec:res-unique}
All 875 keyframes of the eight G2 stretches were labelled, each stretch by one student annotator. Two of the four urban stretches, both on unpaved streets in Chipata, contained no pothole. On two stretches the annotators reused pothole identifiers for potholes seen far apart, so an identifier that recurred after more than five keyframes was counted as a new pothole; on one trunk-road stretch (g2s06) a single identifier was given to 33 boxes, twice within the same keyframe in places, and that stretch was left out of the totals. The remaining seven stretches contained 191 annotated potholes (106 urban, 85 trunk). The position of each keyframe was interpolated from overlay readings taken every 10~s along the clip, which assumes that the overlay was read correctly.
Merging was evaluated in two settings. In the first, every annotated pothole box was treated as a detection, which isolates merging from detector error; in the second, the default detector was run at its threshold of 0.4 on the same keyframes, as in the live application. Even with perfect detections, merging within 15~m reported 64 potholes for the 191 annotated, an undercount of 67\% (Table~\ref{tab:g2}). The error came almost entirely from neighbouring potholes being joined: 148 annotated potholes were absorbed into a merged pothole that already held another one, whereas splitting one pothole into two or more merged potholes added only 21 duplicates (11\%). Because each detection takes the position of the vehicle, potholes seen in the same keyframe always share a position, and on urban streets, at 5 to 8~m between keyframes, consecutive keyframes also fall within 15~m of one another; on g2s04, 96 annotated potholes in 858~m were merged into 15. A smaller radius helped little: at 5~m the merged count was 94 and the duplicates rose to 47, and at 25~m the count fell to 47.
With the default detector, 15 of the 191 annotated potholes (7.9\%) were detected at least once, and the merged inventory held 52 potholes, of which 40 contained only false detections, including nine on stones, shadows and debris on the two stretches without potholes. The detected count was thus 73\% below the annotated count, and most of the potholes that the inventory did report were not potholes.

\begin{table}[!htbp]
\centering
\caption{Unique potholes per G2 stretch: annotated potholes (U) against merged potholes (M), within 15~m, with every annotated box treated as a detection (oracle) and with the default detector at 0.4. D: potholes split into more than one merged pothole (extra merged potholes); W: potholes absorbed into a merged pothole that already held another. $^{a}$Identifier reused within a keyframe; left out of the totals.}
\label{tab:g2}
\footnotesize
\setlength{\tabcolsep}{3.5pt}
\begin{tabular}{llrrrrrrrrr}
\toprule
 & & & & & \multicolumn{3}{c}{Oracle} & \multicolumn{3}{c}{Default detector} \\
\cmidrule(lr){6-8}\cmidrule(lr){9-11}
Stretch & Road & Keyframes & Length (m) & U & M & D & W & Found & M & False only \\
\midrule
g2s01 & Urban & 170 & 1,005 & 10 & 6 & 5 & 9 & 0 & 6 & 6 \\
g2s02 & Urban & 140 & 1,009 & 0 & 0 & 0 & 0 & 0 & 2 & 2 \\
g2s03 & Urban & 110 & 917 & 0 & 0 & 0 & 0 & 0 & 7 & 7 \\
g2s04 & Urban & 170 & 858 & 96 & 15 & 7 & 88 & 9 & 19 & 12 \\
g2s05 & Trunk & 60 & 1,020 & 7 & 8 & 4 & 3 & 3 & 6 & 4 \\
g2s06$^{a}$ & Trunk & 105 & 1,150 & 9 & 13 & 6 & 2 & 1 & 2 & 1 \\
g2s07 & Trunk & 45 & 1,179 & 38 & 15 & 0 & 23 & 1 & 1 & 0 \\
g2s08 & Trunk & 75 & 1,031 & 40 & 20 & 5 & 25 & 2 & 11 & 9 \\
\midrule
Urban & & 590 & 3,789 & 106 & 21 & 12 & 97 & 9 & 34 & 27 \\
Trunk$^{a}$ & & 180 & 3,230 & 85 & 43 & 9 & 51 & 6 & 18 & 13 \\
Total$^{a}$ & & 770 & 7,019 & 191 & 64 & 21 & 148 & 15 & 52 & 40 \\
\bottomrule
\end{tabular}
\end{table}

\subsubsection{Positioning from the Box}\label{sec:res-groundpos}
\begin{figure}[!tbp]
\centering
\includegraphics[width=\textwidth]{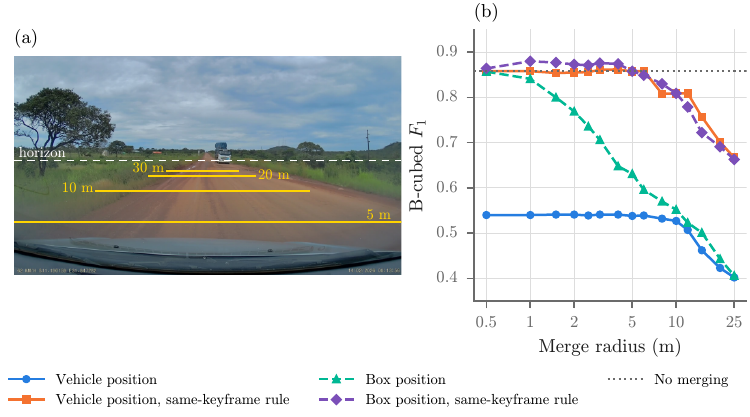}
\caption{Positioning potholes from their boxes. (a)~Distances ahead of the camera according to the calibration, drawn 8~m wide on a keyframe of stretch g2s08; (b)~grouping of the annotated boxes into potholes (B-cubed F1) against the merge radius for the four versions of merging, with no merging as the dotted line.}
\label{fig:groundpos}
\end{figure}

The camera could be calibrated from the footage for potholes close to the vehicle. The horizon lay at row 688 of 1,440 (interquartile range 657 to 703, 57 instants) and $K$ was 2,019~pixel metres (95\% bootstrap interval 1,936 to 2,148, 27 instants). The focal length, about 1,754~pixels, is the least certain value (interquartile range 1,376 to 1,921, seven bends). Together they imply a camera height of about 1.15~m, which is plausible for a windscreen mount in a saloon car. An error of 25~pixels in the horizon row, about that observed between instants, moves a point by about 1.2~m at a distance of 10~m but by about 5~m at 20~m, so the model is useful mainly within about 10 to 15~m of the vehicle (Figure~\ref{fig:groundpos}(a)). Half of the annotated boxes on each stretch lay within about 8 to 12~m.

The same-keyframe rule accounted for most of the improvement in merging (Table~\ref{tab:groundpos}). Applied to the position of the vehicle at the published radius of 15~m, it raised the reported count from 62 to 163 of 191 potholes and F1 from 0.46 to 0.76. Positioning each pothole from its box as well gave the count closest to the truth, 206, with an F1 of 0.86, higher than the vehicle's position with the same rule and a chosen radius by 0.05 (95\% interval 0.00 to 0.09). It did not, however, group boxes better than leaving them unmerged: the difference in F1 was 0.003 ($-0.018$ to 0.037), although without merging the count rose to 254. The reason is that 149 of the 191 potholes (78\%) were annotated in a single keyframe at one keyframe per second, so there was little to merge, and any radius large enough to join repeated views also joined neighbours (Figure~\ref{fig:groundpos}(b)). Within the uncertainty of the calibration, the F1 of version~D stayed between 0.84 and 0.87.

\begin{table}[!htbp]
\centering
\caption{Merging the 254 annotated boxes of the 191 potholes on seven G2 stretches. Radius: fixed at 15~m, or chosen for each stretch on the other stretches (``chosen''). M: potholes reported; D: extra merged potholes for potholes that were split; W: potholes absorbed into a merged pothole that already held another; P, R and F1: B-cubed precision, recall and F1. The first row is the pipeline's rule with positions interpolated from overlay readings 10~s apart, as in Table~\ref{tab:g2}; the others use the overlay of every keyframe.}
\label{tab:groundpos}
\footnotesize\setlength{\tabcolsep}{4pt}
\begin{tabular}{llrrrrrr}
\toprule
Merging by & Radius & M & D & W & P & R & F1 \\
\midrule
Pipeline (Table~\ref{tab:g2}) & 15~m & 64 & 21 & 148 & 0.31 & 0.89 & 0.47 \\
A: vehicle position & 15~m & 62 & 19 & 148 & 0.31 & 0.92 & 0.46 \\
A: vehicle position & chosen & 86 & 32 & 137 & 0.38 & 0.86 & 0.53 \\
B: vehicle position, same-keyframe rule & 15~m & 163 & 39 & 67 & 0.71 & 0.82 & 0.76 \\
B: vehicle position, same-keyframe rule & chosen & 197 & 47 & 41 & 0.83 & 0.80 & 0.82 \\
C: box position & chosen & 234 & 55 & 12 & 0.95 & 0.78 & 0.86 \\
D: box position, same-keyframe rule & chosen & 206 & 41 & 26 & 0.90 & 0.83 & 0.86 \\
No merging & -- & 254 & 63 & 0 & 1.00 & 0.75 & 0.86 \\
\bottomrule
\end{tabular}
\end{table}

These results isolate merging from detection. With the default detector at 0.4, still only 15 of the 191 potholes were found, and version~D reported 90 potholes, 74 of them false, against 52 and 40 for the pipeline's rule: merging less also removes fewer repeated false detections. Better merging therefore becomes useful only once the detector does.

\subsection{Network-Scale Processing and Service Delivery}\label{sec:res-network}
\subsubsection{Throughput}
Throughput was measured on the computer described in Section~\ref{sec:architecture} over 100 test frames. Measured on two nights with the same frames, the default detector took a median of 452 to 546~ms per frame with one thread (1.83 to 2.21 frames per second) and 286 to 357~ms with four threads (2.80 to 3.49 frames per second); the two other public models took 623 to 845 and 437 to 601~ms with one thread and 387 to 466 and 296 to 347~ms with four. The second night gave the lower figure for every model and thread count; on the same computer and frames, this spread shows how much such measurements vary with background load and temperature. With keyframe extraction (OpenCV decoding of every frame) and overlay reading included, and the detector on one thread, the full pipeline (code of December 6, 2026) processed 48 clips of the network-scale run (7.73~hours of footage recorded at 30 frames per second, 27,817 keyframes) in 5.48~hours, or 0.71~s per keyframe: 1.41 times faster than real time at one keyframe per second. These were the first 30 and the last 18 clips of the first overnight run, at 0.74 and 0.65~s per keyframe respectively; the 31 clips in between, processed while another processing job ran on the same computer, were left out of this figure. The overlay parser positioned 27,190 of these keyframes (97.7\%), 328 (1.2\%) were positioned by interpolation and 299 (1.1\%) were skipped for want of a position; the default detector reported 628 potholes at its threshold of 0.4 in 595 keyframes.

\begin{figure}[!tbp]
\centering
\includegraphics[width=0.78\textwidth]{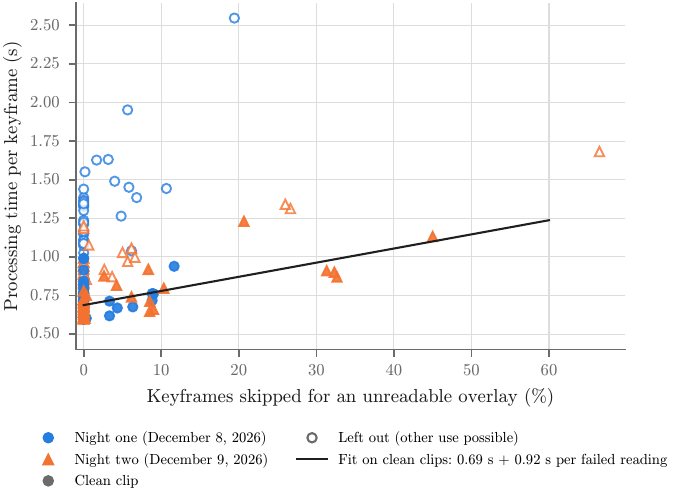}
\caption{Processing time per keyframe against the share of keyframes skipped for an unreadable overlay, per clip, for the two overnight runs (detector on one thread). Open markers are clips left out because other use of the computer could not be ruled out. The line is a least-squares fit on the 97 clean clips (0.69~s plus 0.92~s per failed reading; $R^2 = 0.37$).}
\label{fig:throughput}
\end{figure}

A second overnight run with the same code, decoder and thread count completed three further trips, Lusaka to Livingstone (July 14, 2026; 50 clips), Lusaka (July 10, 2026; 4 clips) and Lusaka (June 28 to July 9, 2026; 36 clips): 14.56~hours of footage and 52,435 keyframes. The overlay was harder to read on the first two of these trips: over the whole run the parser positioned 93.7\% of keyframes, 2.2\% were positioned by interpolation and 4.1\% were skipped, against 1.1\% skipped on the first night. The time per keyframe was compared with that of neighbouring clips and with what the failed overlay readings explained; 41 clips, processed in periods in which it rose suddenly or stayed 10 to 40\% above that level, were left out, as other use of the computer could not be ruled out. The remaining 49 clips (7.95~hours, 28,613 keyframes) took 5.70~hours, or 0.72~s per keyframe (1.40 times real time), in line with the first night. The 34 of these clips in which fewer than 5\% of overlay readings failed ran at 0.66~s per keyframe (1.51 times real time), whereas the other 15 (15\% of keyframes skipped) ran at 0.84~s per keyframe (1.19 times real time). Each failed reading triggers further recognition passes and adds about 0.9~s to its keyframe (Figure~\ref{fig:throughput}), so throughput depends on how legible the overlay is; the two nights are therefore reported separately rather than as one pooled rate. At 0.71 to 0.72~s per keyframe, the 848 selected clips (116.36~hours, of which 39.06~hours were recorded at 60 frames per second and therefore yield two keyframes per second) need about 110 to 112~hours of processing, or about 14 overnight runs of 8~hours on a single computer; 169 of them (27.21~hours of footage) have been processed so far.

\subsubsection{Published Survey Runs}
The twenty-six survey runs published on the Road Condition Monitor by December 22, 2026 were processed on the same computer. Together they comprise 161.81~hours of footage, recorded in 2023, 2024 and 2026, and 811,205 keyframes, of which 761,414 (93.9\%) were positioned from the overlay (Table~\ref{tab:runs}); after merging within each run, they contain 17,674 detections at a confidence of 0.4 or above, in which a pothole passed on several runs is counted once for each. The Lusaka to Mkushi and Mkushi to Chinsali runs together cover the road from Lusaka to Chinsali. The five trips of the network-scale run, which processed them only in part, are all published in full: the Lusaka run of June 28 to July 9, 2026 with 74 clips (36 in the network-scale run), the Lusaka run of July 10 and 13, 2026 with 10 (4), the Lusaka to Livingstone run of July 14, 2026 with 52 (50), the Lusaka run of July 24 to August 4, 2026 with 81 (39) and the Lusaka and Chilanga run of August 4 to 6, 2026 with 56 (40). The Chitambo to Lusaka run (1.22 times real time, detector on four threads) shared the computer with the network-scale run throughout, so its speed is not comparable with that of the other runs. The twenty-two most recent runs used a faster decoder, PyAV \citep{pyav2026}, to read only intra-coded frames, which a video file stores complete rather than as changes from other frames, with the detector on four threads and nothing else running, yet they differed widely: the 56 Lusaka and Chilanga clips of August 4 to 6, 2026 were processed at 2.46 times real time, the 69 Mufulira to Lusaka clips at 2.30 times and the 74 clips of the Lusaka run of June 28 to July 9, 2026 at 2.23 times, whereas the 79 Chipata to Lusaka clips were processed at 1.16 times and the 62 Mkushi to Chinsali clips at 0.84 times; the eight 2023 runs, recorded at 60 frames per second and therefore read at two keyframes per second, were processed at 0.72 to 1.13 times, from 0.72 times for the 27 clips of the Kafue Gorge to Lusaka and Lusaka run of May 26 and 27, 2023 to 1.13 times for the 8 clips of the Lusaka run of May 22, 2023, and the three 2024 runs, also recorded at 60 frames per second, at 0.86 to 1.23 times. The three Lusaka runs of July and August 2026 were processed at 1.63 to 2.46 times real time, against 0.72 to 1.13 times for the eight 2023 runs, six of them also in Lusaka; the cause of this difference was not established. Clip length does not explain the difference, since the three-minute clips of the Lusaka run of June 20 to 26, 2026 were processed at 2.03 times real time and the three-minute Chipata to Lusaka clips at 1.16 times; the rural Chipata to Lusaka run had more detections, and so more close-up crops to save, per keyframe than the two Lusaka runs. The nine runs published by December 18, 2026 on this decoder were all recorded at 2,560$\times$1,440 pixels, and the Mufulira to Lusaka, Mkushi to Chinsali and partial Lusaka to Livingstone trips at about 29 to 31~Mbit/s, so the difference is not explained by resolution, nor among those three trips by bitrate. On the Mufulira to Lusaka run, the processing time per clip also rose from about 218~s to between 311 and 386~s late in the run, for reasons that were not established. A single throughput ratio should therefore not be assumed for this decoder either. Measured as defined in Section~\ref{sec:measures}, turnaround for the twenty-six published runs was between 0.41 and 1.38 times the duration of their footage, from 3.45~hours for the 8.47~hours of the Lusaka and Chilanga run of August 4 to 6, 2026 to 5.09~hours for the 3.68~hours of the Kafue Gorge to Lusaka and Lusaka run of May 26 and 27, 2023. The eight 2023 runs were processed in December 2026, more than three years after the footage was recorded, and the three 2024 runs about two years after, all from an archive on an external drive, with no change to the overlay parser. Merging removed about half of the raw detections on the two Lusaka runs of June 2026 (806 to 409 and 804 to 419), on which the same streets were driven repeatedly, against 22\% on the Chipata to Lusaka run (634 to 492).

\begin{table}[H]
\centering
\caption{Survey runs published on the Road Condition Monitor by December 22, 2026, processed on one commodity computer (OpenCV decoding of every frame, detector on one thread unless marked, every 30th frame (one keyframe per second at 30 frames per second, two at 60), confidence threshold 0.4, merging within 15~m). Processing time is the sum of the processing times of the clips and excludes start-up, pauses and restarts. --: not recorded for this run. $^{a}$Detector on four threads, alongside another processing job. $^{b}$PyAV \citep{pyav2026} decoding of intra-coded frames only, detector on four threads, nothing else running. $^{c}$Interrupted twice; one of the trip's 57 clips could not be read from the archive drive and is excluded.}
\label{tab:runs}
\footnotesize
\setlength{\tabcolsep}{3pt}
\resizebox{\textwidth}{!}{%
\begin{tabular}{lrrrrrrrrr}
\toprule
Run & Clips & Hours & Keyframes & Positioned & Interp. & Skipped & Detections & Merged & Processing (h) \\
\midrule
Chipata, June 16, 2026 & 86 & 4.12 & 14,840 & 11,673 & 1,101 & 2,066 & 1,382 & 628 & 4.95 \\
Chipata, June 17, 2026 & 54 & 2.25 & 8,108 & 7,574 & -- & 534 & 421 & 198 & 2.53 \\
Chinsali--Chitambo, February 14, 2026 & 62 & 8.04 & 28,956 & 27,255 & 1,083 & 618 & 2,902 & 1,875 & 6.04 \\
Chitambo--Lusaka, February 14, 2026$^{a}$ & 52 & 7.53 & 27,128 & 27,062 & 43 & 23 & 815 & 560 & 6.15 \\
Mkushi--Chinsali, February 10, 2026$^{b}$ & 62 & 8.75 & 31,501 & 29,363 & 1,575 & 563 & 3,476 & 2,042 & 10.42 \\
Lusaka--Livingstone (part), March 15, 2026$^{b}$ & 7 & 1.17 & 4,200 & 3,505 & 409 & 286 & 174 & 119 & 0.71 \\
Mufulira--Lusaka, January 21, 2026$^{b}$ & 69 & 10.57 & 38,052 & 35,486 & 1,553 & 1,013 & 3,434 & 1,761 & 4.59 \\
Lusaka--Livingstone, July 14, 2026$^{b}$ & 52 & 8.31 & 29,900 & 26,981 & 649 & 2,270 & 471 & 427 & 4.27 \\
Chipata--Lusaka, June 18, 2026$^{b}$ & 79 & 3.94 & 14,181 & 14,043 & 116 & 22 & 634 & 492 & 3.40 \\
Lusaka, June 20 to 26, 2026$^{b}$ & 143 & 6.64 & 23,918 & 20,733 & 125 & 3,060 & 806 & 409 & 3.27 \\
Lusaka, June 28 to July 9, 2026$^{b}$ & 74 & 10.54 & 37,951 & 36,828 & 769 & 354 & 804 & 419 & 4.73 \\
Lusaka--Kafue Gorge, May 24 to 25, 2023$^{b}$ & 46 & 6.33 & 45,556 & 42,169 & 3,199 & 188 & 1,339 & 799 & 7.82 \\
Lusaka--Sinda, July 1 to 2, 2023$^{b,c}$ & 56 & 7.24 & 52,140 & 48,443 & 3,036 & 661 & 1,318 & 780 & 9.43 \\
Lusaka, July 10 and 13, 2026$^{b}$ & 10 & 1.27 & 4,573 & 3,529 & 57 & 987 & 76 & 46 & 0.78 \\
Lusaka, July 24 to August 4, 2026$^{b}$ & 81 & 10.46 & 37,675 & 36,008 & 923 & 744 & 754 & 451 & 4.92 \\
Lusaka and Chilanga, August 4 to 6, 2026$^{b}$ & 56 & 8.47 & 30,494 & 29,617 & 356 & 521 & 710 & 442 & 3.45 \\
Lusaka, November 9 to 15, 2024$^{b}$ & 19 & 2.56 & 18,403 & 17,714 & 556 & 133 & 771 & 235 & 2.98 \\
Lusaka--Mkushi, February 9, 2026$^{b}$ & 41 & 6.25 & 22,492 & 20,422 & 1,379 & 691 & 1,193 & 678 & 2.98 \\
Lusaka, November 29 to December 6, 2024$^{b}$ & 76 & 10.21 & 73,557 & 71,061 & 1,513 & 983 & 4,412 & 1,328 & 9.51 \\
Livingstone--Lusaka, November 7 to 8, 2024$^{b}$ & 65 & 10.16 & 73,129 & 71,401 & 1,617 & 111 & 3,554 & 1,427 & 8.26 \\
Lusaka, May 22, 2023$^{b}$ & 8 & 1.24 & 8,934 & 8,861 & 29 & 44 & 172 & 114 & 1.10 \\
Kafue Gorge--Lusaka and Lusaka, May 26 and 27, 2023$^{b}$ & 27 & 3.68 & 26,509 & 24,722 & 1,624 & 163 & 562 & 390 & 5.09 \\
Lusaka, June 2 to 11, 2023$^{b}$ & 33 & 4.12 & 29,673 & 27,468 & 1,310 & 895 & 1,138 & 352 & 4.41 \\
Lusaka, June 24 to 30, 2023$^{b}$ & 73 & 7.82 & 56,335 & 52,022 & 3,010 & 1,303 & 2,683 & 768 & 9.39 \\
Lusaka, July 3 to 15, 2023$^{b}$ & 39 & 4.75 & 34,176 & 32,450 & 1,213 & 513 & 1,006 & 408 & 5.33 \\
Lusaka, July 16 to 26, 2023$^{b}$ & 53 & 5.39 & 38,824 & 35,024 & 2,462 & 1,338 & 1,338 & 526 & 6.70 \\
\midrule
Total & 1,423 & 161.81 & 811,205 & 761,414 & & 20,084 & 36,345 & 17,674 & 133.20 \\
\bottomrule
\end{tabular}}
\end{table}
\subsubsection{Cost}
Leaving out the computer, which is a general work machine, fuel rather than equipment accounts for most of the cost of a drive made only to survey: about USD~0.10 of USD~0.13 per kilometre (Table~\ref{tab:cost}). The dashcam, a VIOFO A119~V3 with GPS, and a 128~GB memory card were bought for USD~134.98 on December 31, 2022, and a replacement memory card for ZMW~850 (about USD~38) on August 22, 2025; the computer, a renewed laptop (Lenovo ThinkPad T14 Gen~2), cost USD~728.37 on January 6, 2026. Spread over the at least 5,194~km recorded with the dashcam so far (Table~\ref{tab:corpus}), the dashcam and memory cards amount to about USD~0.033 (ZMW~0.74) per kilometre, or USD~0.17 (ZMW~3.86) with the computer included, and both fall as more kilometres are recorded. On the trip from Lusaka to Chinsali and back of February 9 to 15, 2026, about 121~L of fuel were bought on the way, at ZMW~27.88 per litre, for at least 1,512~km of recorded driving, or at most ZMW~2.24 (about USD~0.10) per kilometre. A drive made only to survey would therefore cost about USD~0.13 (ZMW~2.98) per kilometre without the computer and USD~0.27 (ZMW~6.10) with it, before staff time. By comparison, the RDA's draft 2024 work plan budgets ZMW~8 million for road condition surveys of trunk, main, district, primary feeder and urban roads, including asset valuation \citep{rda2024rsawp}; spread over the 67,671~km network, this is about ZMW~118 per kilometre. The two figures are not like for like: the RDA's surveys measure the whole condition of the road and value it as an asset, whereas the pipeline records only potholes and, as the RQ3 results show, not yet reliably.

\begin{table}[!htbp]
\centering
\caption{Cost of the equipment and of a drive made only to survey, per kilometre of footage, against the RDA's budget for road condition surveys. Equipment is spread over the at least 5,194~km recorded with the dashcam so far (Table~\ref{tab:corpus}); prices paid in US dollars are converted at ZMW~22.21 to the dollar. Staff time is not costed.}
\label{tab:cost}
\small
\resizebox{\textwidth}{!}{%
\begin{tabular}{llrrrr}
\toprule
Item & Bought & USD & ZMW & USD/km & ZMW/km \\
\midrule
Dashcam (VIOFO A119~V3) and 128~GB card & December 31, 2022 & 134.98 & 2,998 & 0.026 & 0.58 \\
Replacement memory card & August 22, 2025 & 38.27 & 850 & 0.007 & 0.16 \\
Computer (ThinkPad T14 Gen~2, renewed) & January 6, 2026 & 728.37 & 16,177 & 0.140 & 3.11 \\
\midrule
Equipment without the computer & & 173.25 & 3,848 & 0.033 & 0.74 \\
Equipment with the computer & & 901.62 & 20,025 & 0.174 & 3.86 \\
Fuel, Lusaka--Chinsali and back & February 9--15, 2026 & & & 0.101 & 2.24 \\
Survey-only drive, without the computer & & & & 0.134 & 2.98 \\
Survey-only drive, with the computer & & & & 0.274 & 6.10 \\
\midrule
RDA road condition surveys, draft 2024 plan & & & 8,000,000 & 5.32 & 118 \\
\bottomrule
\end{tabular}}
\end{table}

\subsubsection{Network-Scale Run}
The network-scale run had completed five trips, all from 2026, when it was stopped; the other 679 selected clips have not yet been processed. The five trips (169 clips, 27.21~hours of footage, about 1,049~km of track) gave 97,966 keyframes and 2,029 detections at a confidence of 0.4 or above, which merged into 1,455 potholes, or 1.39 per kilometre driven; processing took 23.82~hours, 0.88 times the duration of the footage, on a computer that was also used for other work. By district, the density of merged potholes ranged from 0.22 per kilometre in Kazungula to 1.88 in Lusaka (530~km) and 2.18 in Pemba (28~km), among the 12 districts with at least 20~km of track. In view of the RQ3 and RQ4 results, these figures describe what the default detector reports rather than the condition of the roads: most of its detections at 0.4 are false, and merging joins neighbouring potholes, so the densities are not comparable between districts with different road surfaces and are not shown as maps. A check of all published detections found that 9\% of them (1,596 of 17,674) are unlikely to be potholes, because the box is at the same place on the screen as at least five others from the same run and day (an IoU of 0.8 or more; 741 detections), as with a fitting on the vehicle's dashboard, covers more than a tenth of the frame (672), or ends above the road, with its lower edge in the top 600 of the 1,440 rows of the frame (360); some detections meet more than one rule. The corresponding author judged the close-up crops of 114 of them, in mixed order and without being shown the rule or the confidence: none of the 100 picked at random showed road damage (95\% confidence interval 0 to 3.6\%), whereas three of the 14 that had been selected as possible damage did, so the rules are almost, but not entirely, free of error. For the first two rules, this share ranged from almost none to 24\% between runs, so detection counts are not comparable between runs either. The application has not shown these detections since December 23, 2026, which leaves 16,078, of which 7,999 are at 50\% and above.

\subsubsection{Share of Real Detections and the Filter}\label{sec:res-photo}
Of the 900 detections picked at random from the published map, 206 showed road damage (23\%; 95\% interval 20 to 26\%), 120 a repaired patch in good condition (13\%), 332 no damage or another vehicle (37\%), and 242 could not be judged from the crop (27\%). The three samples agreed, at 20, 25 and 23\%. The share was 27\% (23 to 32\%) for detections at a confidence of 50\% and above, 26\% (201 of 779) by day and 4\% (5 of 121) in the dark, where the map should not be relied upon. It is higher than the precision of 0.07 in Table~\ref{tab:detectors} because the two answer different questions: a crop counts here if it shows any road damage, including broken edges and surfaces, whereas a detection counts there only if its box overlaps an annotated pothole by half. On the 50 crops judged twice, the same answer was given for 35 (70\%; $\kappa$ 0.60), and the same decision between damage and no damage for 46 (92\%; $\kappa$ 0.75).

As outlined in Table~\ref{tab:filter}, on crops that it had not learned from the filter hid 281 of the 332 clearly false detections (85\%), but only three of the 206 that showed damage (1\%), so that the share of road damage among the detections left rose from 23 to 38\%. The gain was smaller where it is needed most. On the test frames, the filter removed 50 of the default detector's 113 false detections and kept all eight correct ones, but it removed only 5 of 33 on the frames taken from original recordings, against 45 of 80 on those from the YouTube uploads of Lusaka. On the map, too, it hid only 37 of 70 false detections on the eight runs of those trips. False detections in town are often kerbs, vehicles or plants, which are easy to tell from a road, whereas on country and gravel roads they are mostly stones, shadows and worn surface, which resemble damage. The filter would also have rejected 14 of the 201 annotated potholes (7\%). It has been used by the application since December 24, 2026, after the version described in this paper, and leaves 9,514 of the 17,674 detections on the map.

\begin{table}[!htbp]
\centering
\caption{Results of the filter for false detections. Published map: 900 random detections judged by the corresponding author, none of which the filter had been trained on when it scored them. Test frames: detections of the default detector at 0.4, with the runs that share trips with these frames left out of training; exploratory, as earlier versions had been scored on them.}
\label{tab:filter}
\footnotesize\setlength{\tabcolsep}{4pt}
\begin{tabular}{llrrr}
\toprule
Test & Group & Number & Hidden & Share hidden \\
\midrule
Published map & Road damage & 206 & 3 & 1\% \\
 & Repaired patch & 120 & 10 & 8\% \\
 & No damage or another vehicle & 332 & 281 & 85\% \\
 & Unclear & 242 & 76 & 31\% \\
\midrule
Test frames & Correct detections & 8 & 0 & 0\% \\
 & False detections, original recordings & 33 & 5 & 15\% \\
 & False detections, YouTube uploads & 80 & 45 & 56\% \\
 & Annotated potholes & 201 & 14 & 7\% \\
\bottomrule
\end{tabular}
\end{table}

\section{Discussion}\label{sec:discussion}
As earlier outlined, RQ1 asked what Zambia's road authorities require of an automated pothole inventory. The interviews suggest that the authorities lack a usable record of potholes more than they lack a way of finding them: both already find potholes by driving and looking (T1), but the findings are kept in record books, on laptops or in post-survey analyses, none of which places them on a map (T3). Of the nine requirements in Table~\ref{tab:requirements}, the pipeline meets R2, R3, R5, R6 and R9; it meets R4 after processing rather than in real time, and R7 and R8 only in part, since footage is uploaded by staff only and the size of each pothole is not estimated. R1 is met in form but, as the RQ3 results show, not yet in accuracy. These needs are consistent with the developing-country framing of \citet{kyem2024advancing}, who argue for detectors trained on locally collected footage; the Zambian interviews suggest, in addition, that the date of each detection and its attribution to the area responsible for it matter to the authorities as much as detection itself. Furthermore, the RDA funds road condition surveys as separate line items, and its 2024 condition assessment covered only selected roads (Section~\ref{sec:roads}); footage recorded during routine drives could arguably supplement those surveys between survey cycles without a dedicated survey vehicle.

The pipeline also differs from iWatchRoad \citep{sahoo2025iwatchroad} in how detections are positioned. iWatchRoad reads only the timestamp from each frame and takes positions from a separately recorded GPS log, whereas the pipeline reads the position itself from the overlay. Footage therefore needs no second device and no synchronisation, and older footage, including the 2023--2024 public uploads, can be positioned after the fact. The price of this approach is its dependence on the legibility of the overlay: 4.1\% of keyframes were skipped for want of a position on the second overnight run, against 1.1\% on the first, and each failed reading slowed processing.
As earlier outlined, RQ2 asked how accurately the position and time of each frame can be recovered from the burned-in overlay of a consumer dashcam without access to its telemetry. Against G3, the error-correcting parser recovered 97.6\% of latitudes, 93.9\% of longitudes and about 97\% of speeds, dates and times, roughly doubling the share of correct coordinates in raw OCR output; effectively, reading the overlay is accurate enough to place most detections without a separate GPS log. The remaining errors matter more than their share suggests, however. A misread digit in the second decimal place moves a detection by several kilometres, and when the same digit is misread in most consecutive keyframes, as on parts of the Chipata run, the filters accept the error because they compare each position with its neighbours. Interestingly enough, the filters as evaluated mainly removed isolated wild readings and filled gaps; they did not detect systematic misreadings, and the clock pass, while within 1~s, loses the exact second. Checking each position against road centrelines or the speed shown in the overlay, and rounding rather than truncating the repaired time, would arguably address both weaknesses.
RQ4 asked how accurately the merging of repeated detections recovers the number of unique potholes on a stretch of road. Against G2, merging within 15~m of the vehicle's position undercounted heavily even with perfect detections, by 67\% over seven stretches, because it cannot separate potholes seen together or a few metres apart; it rarely counted one pothole twice. Fundamentally, a merged detection is therefore better read as a location at which potholes were seen than as one pothole, and the count of keyframes kept with it says how long the vehicle saw potholes there rather than how many there were. The remedy proved simpler than expected. Never merging two boxes from one keyframe removed most of the error without any calibration, and positioning each pothole from its box, with a calibration taken from the footage itself, brought the count to within 8\% of the truth. The gain over not merging at all was in the count only, however, not in the grouping, because most potholes were seen in a single keyframe; denser keyframes would give positions from boxes more to work with. With the default detector, the inventory's counts depended far more on detection than on merging: it reported 52 potholes for 191, 40 of them false. Until the detector improves, the inventory can arguably serve only to direct inspectors to stretches worth a look, not to count potholes.

As earlier outlined, RQ3 asked how well publicly available pothole detectors perform on Zambian dashcam footage. The answer from the adjudicated test frames is that none of them can be used as it is: the best of the three, the default detector, reached an mAP50 of 0.024 and recalled 4\% of the potholes at the application's threshold of 0.4 (Table~\ref{tab:detectors} and Figure~\ref{fig:prcurves}). Fine-tuning on public road-damage images from four countries did not close the gap; models that reached an mAP50 of about 0.5 on held-out public images reached 0.013 and 0.015 on Zambian frames. Adding 596 locally labelled frames helped more than any change at inference: YOLO11n then reached an mAP50 of 0.025, marginally above the default detector's 0.024, without having suggested the labels, and could find 44\% of the potholes at some threshold rather than 25\%, although its recall at 0.4 remained 1\%. This is consistent with the finding of \citet{arya2021deep} that detectors trained on one country's roads transfer imperfectly to another's, and the gap is arguably wider here, since none of the RDD2022 countries is in Africa and the footage comes from a windscreen-mounted consumer camera rather than a phone held close to the road.

The choice of detector matters, but it is not the main obstacle. A general detector prompted with one word scored higher than any detector made for potholes, which suggests that the narrow public training sets of the latter, rather than the task itself, limit how far they transfer. On identical training images, RF-DETR did better than YOLO11, possibly because its image encoder was pretrained on far more varied images. Even so, it missed 88\% of the potholes at 0.4, and four in five of its detections were false. Interestingly enough, much of what the detectors report on the published map is damage of another kind, or a repair: of the detections that could be judged, half showed road damage or a patch. The inventory is thus of more use to an inspector than its precision for potholes suggests, and a filter trained on a few hundred quick judgements made it cleaner at little cost; it cannot, however, add the potholes that the detector missed.

Three factors appear to explain the result. First, the potholes are small at the model input: 73\% measured under 32 pixels, the size that the COCO evaluation treats as small \citep{lin2014microsoft} and at which detectors typically score lowest. Tiled inference raised the share of potholes that the models could find at any threshold, most of all for the smallest ones (Figure~\ref{fig:recallsize}), but it did not raise precision, because the tiles added many more false positives than true ones. Secondly, the detectors have not seen Zambian road surfaces: none found a pothole at 0.4 on gravel or earth roads, at night or at dusk, and many false positives fell on divider blocks, debris, dark patches and reflections that are common on these roads (Figure~\ref{fig:examples}). Thirdly, the default detector's lead over the fine-tuned models is partly an artefact of pre-labelling. On the 173 adjudicated boxes that did not originate as its own pre-labels, it recalled 6\%, no more than the fine-tuned models, so its higher score should not be read as better transfer. Effectively, the measured results indicate that a usable detector for Zambian roads requires local training data. The local-pool models show that even 102 pothole boxes help, but they are far too few: more local labels are needed before the detector can be relied upon. Training on tiles did not remove this need: it helped only the larger model, and only once all 88 potholes in the training frames were used.

RQ5 asked what coverage, throughput and cost the pipeline achieves on a commodity computer. On a single computer, the full pipeline processed footage at about 1.4 times real time on both overnight runs, between about 1.2 and 1.5 times depending on how legible the overlay was (Figure~\ref{fig:throughput}), and the twenty-six published runs, 161.81~hours of footage, took 133.20~hours to process, at 0.72 to 2.46 times real time. In practice, the footage of one day's driving can be processed in about one night and published the following day. By comparison, the LCC records its weekly inspections in site record books, and the RDA determines the location and size of potholes only in post-survey analysis (T3). Coverage is limited by driving rather than by processing: the 2026 footage alone covers at least 2,030~km in seven provinces, yet the 848 clips selected from the whole corpus would occupy one computer for about 14 overnight runs; since clips are processed independently, this work could arguably be shared between several computers.
The cost of the approach is small at the margin. Footage recorded on drives that are made anyway costs only the equipment, about USD~0.03 per kilometre so far for the dashcam and memory cards, and a drive made only to survey adds roughly USD~0.10 per kilometre in fuel. These figures leave out staff time and the cost of a vehicle, and they buy far less than an instrumented survey; their relevance is rather that a road authority's existing inspection drives, such as the LCC's weekly inspections, could carry a dashcam at almost no additional cost. Such footage also keeps its value: the 2024 and 2023 trips were mined for potholes two to more than three years after they were driven.

\subsection{Threats to Validity}
Several limitations should be borne in mind. First, positional accuracy was not measured against field ground truth: the recorded position is that of the vehicle, not of the pothole, and G3 measures how accurately the overlay was read rather than how accurate the dashcam's GPS receiver is. Secondly, the requirements rest on two interviews with four participants from two organisations in one city, held in 2024; they are indicative of the needs of Zambian road authorities rather than representative of them. Thirdly, all the footage was recorded with one camera model mounted in one vehicle, so the results may not transfer to other cameras or mounting heights, and the YouTube uploads are re-encoded at lower resolution. In addition, night frames make up only a small share of the test split. Merging within 15~m joins neighbouring potholes, as G2 shows. Positions from boxes assume a flat road and a camera without roll, rest on a calibration that was not checked against surveyed points, and were scored on five stretches with potholes, two of them urban; their accuracy in metres was not measured, only their effect on grouping. The baseline without merging was added after the other versions had been scored. G2 was annotated by one student per stretch, identifiers reused for distant potholes were split by a rule, one stretch was left out, and keyframe positions were interpolated from overlay readings 10~s apart. Because the test frames were pre-labelled by the default detector, annotators may have kept its boxes where they would otherwise have drawn them differently; this anchoring can favour the default detector over the other models, so its scores are reported alongside the share of ground-truth boxes that originated as pre-labels. The labels were adjudicated by one person, and only the frames that an annotator had boxed or disputed and a sample of the empty frames were reviewed; the remaining empty frames kept the annotators' label, and the sample suggests that about 4\% of them contain a pothole. The electoral boundaries used for area attribution date from 2016--2021 and were simplified, whereas the 2026 delimitation created new constituencies; the boundary layers also contained errors, corrected in the application, in which one ward was attributed to the wrong district and the name of one district, and of the constituency of the same name, was misspelt. Fourthly, archived footage cannot always be read: one ten-minute clip of the 2023 Sinda trip could not be read from the external drive (an input/output error on two attempts) and is missing from that run; the application lists such trips on its Statistics page and marks them on the map. RF-DETR was trained once, so its result does not show how much repeated training would vary, and the intervals treat test frames as independent although some come from the same clip. All crops of the photo check were judged by one author, quickly (a median of 1.4~s per crop) and at small size, and a quarter of them could not be judged; the first sample was drawn before, and the other two after, 87 detections on other vehicles had been hidden. The filter learned from the same person's judgements, and earlier versions of it had been scored on the test frames. Finally, one of the public detectors is licensed under the GNU Affero General Public License, version 3, which constrains its use in deployed services.

\section{Conclusion, Ongoing and Future Work}\label{sec:conclusion}
This paper was aimed at demonstrating the feasibility of turning consumer dashcam footage into a pothole inventory that is useful to road agencies in a resource-constrained setting. Interviews with the RDA and the LCC showed that both authorities find potholes by visual inspection and keep the results in forms that cannot be mapped, and nine requirements were derived from them (RQ1). The vehicle's position and time could be read from the burned-in overlay for most frames: the error-correcting parser recovered 94 to 98\% of the overlay fields, although digits misread consistently across consecutive frames escaped the spatio-temporal filters (RQ2). None of the three publicly available detectors evaluated transferred well to Zambian roads: the best reached an mAP50 of 0.024 on 1,124 adjudicated test frames, fine-tuning on public road-damage images from four countries did not improve on it, and adding 596 locally labelled frames only matched it (0.025), although it raised the share of potholes that could be found at some threshold from 25 to 44\%. A text-prompted detector (0.046) and a detection transformer trained on the same images (0.057) scored higher, but still too low for unsupervised use; 23\% of the detections on the published map showed road damage (RQ3). Merging detections within 15~m of the vehicle's position joined neighbouring potholes, so that even perfect detections would have given 64 potholes for the 191 annotated on seven stretches; positioning each pothole from its box gave 206 (RQ4). On a commodity computer, the pipeline processed footage about 1.4 times faster than real time, so that one day's driving can be published after about one night of processing (RQ5). Effectively, the processing and publication parts of the pipeline can already be run on low-cost hardware, whereas detection requires locally labelled training data before the inventory can be relied upon.

\subsection{Ongoing Work}
The work presented in this paper is being extended in the following ways.
\begin{itemize}
    \item \textit{Detection of other road defects.} An MSc in Computer Science project at the University of Zambia is investigating the approaches currently used to detect road defects, and is to design and implement models and end-user tools for detecting defects beyond potholes, such as cracking and rutting, on Zambian roads.
    \item \textit{Analysis of road traffic control devices.} A second MSc in Computer Science project is investigating road signs, traffic signals and road markings: how road users perceive their presence on Zambian roads, how they can be classified automatically, and where they are missing or inadequate.
    \item \textit{Dataset and pilot.} A proposal submitted to the Affiliated Centre Programme of Data Science Africa covers work planned for 2027, subject to confirmation of funding. The planned work on roads includes repeated dashcam survey drives in Lusaka; an openly released dataset of road signs, signals, markings and defects, labelled with civil engineering students following the traffic signs manual of the Southern African Development Community; and a pilot of the road condition map, validated against field inspections.
\end{itemize}

\subsection{Future Work}
\begin{itemize}
    \item Field verification of pothole positions with handheld GNSS receivers on selected routes, planned as part of the research group's work from 2027.
    \item Estimation of pothole size and severity, which the RDA requires for funding decisions.
    \item Labelling of more local frames, and denser keyframes, so that potholes positioned from their boxes are seen more than once.
    \item Replacing the deployed detector once a locally fine-tuned model, of which RF-DETR is the first candidate, is clearly better on the Zambian test set, for footage recorded from then on; judgement of the published detections by several people; and an evaluation of the application's comparison between periods, which must allow for the 2023 and 2024 footage being read at twice the keyframe rate of the 2026 footage.
    \item Public and contractor uploads of dashcam footage, as requested by the LCC, with moderation and anonymisation.
    \item Automatic checks of lane width, as requested by the RDA.
    \item Attribution of each detected pothole to the class of its road and to the road authority responsible for it (Section~\ref{sec:roads}), so that each authority receives the potholes for which it is responsible.
    \item Updating area attribution to the 2026 constituency boundaries.
\end{itemize}

\subsection{Practical Implications}
For under-resourced road agencies in the so-called Global South, the results have three implications. First, the equipment required is modest: the footage was recorded in one vehicle with one consumer dashcam that writes its GPS position on the video, processed on one commodity computer, and published from a virtual machine with one virtual CPU that is shared with another website (Section~\ref{sec:architecture}). Secondly, publicly available pothole detectors should not be used as they are: on Zambian roads, the best of them found 4\% of potholes at its operating threshold, and at that threshold none found a pothole on gravel or earth roads, at night or at dusk. A person should check what the map shows before it is acted upon, as about one in four of its detections showed road damage. Thirdly, local labelling cannot be skipped, but it is within reach of a small team; four student annotators completed 1,288 test-frame assignments at a mean of 22 to 56~s per frame, and the 596 local frames that they labelled for fine-tuning raised the share of potholes that YOLO11n could find from 25 to 44\%.

\section*{Data and Code Availability}
The code of the pipeline, the evaluation harness and the Road Condition Monitor is available under an open-source licence (AGPL-3.0) at \url{https://github.com/DataLab-UNZA/code-unza25-pothole_detector}, and the deployed application at \url{https://datalab.unza.zm/apps/road-condition/}. The evaluation harness, with the scripts, notebooks and result files of the experiments, is in release \texttt{potholepaper26-journal-v1} of the repository, in \texttt{evaluation/potholepaper26}; release \texttt{potholepaper26-arxiv-v1} holds those of the first version of this paper. Two releases hold the application: \texttt{road-condition-monitor-arxiv-v1}, with all 17,674 published detections, and \texttt{road-condition-monitor-journal-v1}, the version described in this paper, which shows 16,078 of them. A later release, version~2.0.0, is archived on Zenodo \citep{phiri2026rcmsoftware}; it holds the photo checks and the filter for false detections, and its map leaves out the markers that the filter rejects and shows 9,514 detections. The anonymised evaluation set---verified frames, annotations, the hand-transcribed overlays and the track-level annotations---is released on Kaggle as the Zambian Dashcam Pothole Evaluation Set \citep{phiri2026potholeset} under a Creative Commons Attribution 4.0 International licence, with a datasheet following \citet{gebru2021datasheets}; version~2 holds seven of the eight G2 stretches. Video is not released. The interview transcripts are not released, in order to protect the participants.

\section*{Ethics Statement}
The interviews were conducted as part of the 2024 capstone project under ethical clearance from the Humanities and Social Sciences Research Ethics Committee of The University of Zambia, reference HSSREC 2024-AUG-029. A research introductory letter from the University (July 22, 2024) and inquiry letters to both organisations (August 12, 2024) requested permission for the study; neither organisation issued a formal permission letter, and each instead set the date on which the team could visit and conduct the interview. Participants are identified in this paper by role only. The footage was recorded by the corresponding author from his own vehicle on public roads, and no participant was recruited for it. Faces and number plates were blurred in the frames of the evaluation set before they left the authors' machines. Each frame was then opened in the labelling tool by an annotator, who could mark any face or number plate that was still readable; the 47 areas marked, in 28 frames, were blurred as well. These steps were not sufficient. After version~1 of the set had been published, two licence plate detectors and a face detector were used on all 1,894 test and G2 frames at full resolution, and 890 further areas showing plates or faces, in 513 frames, were confirmed by the corresponding author and blurred in version~2, which replaces version~1. Some small plates and faces may still have been missed. Only still frames are released. The close-up crops shown on the Road Condition Monitor were checked only after they had first been published. In December 2026, two licence plate detectors and a face detector were used on the 17,674 published crops, and 742 likely number plates and 16 faces, in 581 crops, were blurred. The corresponding author then looked at the 581 blurred crops and at a random sample of 300 of the others, and found no readable plate or recognisable face in either (0 of 300; 95\% Wilson score interval 0--1.3\%). A very small plate may still have been missed. New survey runs cannot be published until their crops have been checked.

\section*{Funding}
This research did not receive any specific grant from funding agencies in the public, commercial, or not-for-profit sectors.

\section*{Acknowledgements}
The authors thank the participants at the Road Development Agency and the Lusaka City Council for their time.

\section*{CRediT Authorship Contribution Statement}
\textbf{Lighton Phiri:} Conceptualization, Methodology, Software, Validation, Formal analysis, Investigation, Resources, Data curation, Writing -- original draft, Writing -- review \& editing, Visualization, Supervision, Project administration. \textbf{Peter Daka, Lloyd Hangoma, Harris Shikapande and David Tembo:} Investigation (requirements interviews), Software (prototype pothole detection model), Data curation, Writing -- review \& editing.

\section*{Declaration of Generative Artificial Intelligence Use}
During the preparation of this work the authors used Claude (Anthropic) for assistance with code development and with preparing and editing the text and diagrams. After using this tool, the authors reviewed and edited the content as needed and take full responsibility for the content of the published article.

\appendix
\section{Interview Guide}\label{app:guide}
The guide used for the semi-structured interviews in August 2024 is reproduced below, with small corrections to spelling and punctuation. The interviewers first introduced themselves and the study, asked for permission to record, and explained that taking part was voluntary, that any question could be skipped and that the interview could be stopped at any time. Not every question was put to both organisations, and follow-up questions were added during the interviews.

\medskip\noindent\textit{Understanding workflow}
\begin{enumerate}
\item Could you please tell us about your role and background in road monitoring?
\item What are your main responsibilities in this role?
\item How long have you been involved in monitoring the state of roads?
\item Can you walk us through a typical day of road monitoring in your job?
\item How many people are involved in the road monitoring process in your organisation?
\item Briefly outline the techniques that you use to monitor roads.
\item Briefly describe the techniques used to monitor cracks, potholes and other road defects.
\item Are there any specific tools or hardware used in the monitoring of roads for potholes?
\item Do you require a vehicle to monitor the state of roads? If so, how many vehicles are generally used?
\item How often do you monitor the state of roads?
\setcounter{guideq}{\value{enumi}}
\end{enumerate}
\noindent\textit{Understanding challenges}
\begin{enumerate}
\setcounter{enumi}{\value{guideq}}
\item What are some of the biggest challenges you face in road monitoring?
\item How do you document the challenges faced in the process of monitoring the road?
\item How do you document the outcomes of the monitoring process?
\item How do you keep track of the problematic areas?
\item How long does it take to complete monitoring a specific stretch of road?
\item If you can, please share how much it costs to complete monitoring a specific stretch of road.
\item What if we were to mount a dash camera connected to an application that detects potholes and shows them on a map interface: would it be of help in the monitoring of roads?
\setcounter{guideq}{\value{enumi}}
\end{enumerate}
\noindent\textit{Ending}
\begin{enumerate}
\setcounter{enumi}{\value{guideq}}
\item Do you have any general comments or suggestions?
\end{enumerate}

\section{Pipeline Parameters and Accepted Misreadings}\label{app:params}
\setcounter{table}{0}\renewcommand{\thetable}{B.\arabic{table}}%
Table~\ref{tab:params} lists the settings of the released pipeline, and Table~\ref{tab:misread} the characters that the overlay parser accepts in place of the correct ones. Two settings are specific to Zambia and would have to be changed for another country: the bounding box, and the assumption that latitudes are south and longitudes east where the letters are lost.

\begin{table}[H]
\centering
\caption{Settings of the pipeline.}
\label{tab:params}
\footnotesize
\begin{tabular}{@{}p{0.16\textwidth}p{0.46\textwidth}p{0.32\textwidth}@{}}
\toprule
Stage & Setting & Value \\
\midrule
Keyframes & Interval & every 30th frame \\
Overlay reading & Strip read & bottom 5.5\% of the frame \\
 & Brightness thresholds, in order (0 to 255) & 140, 180, 110, automatic (Otsu) \\
 & Bounding box of Zambia, latitude & 18.6$^\circ$~S to 8.0$^\circ$~S \\
 & Bounding box of Zambia, longitude & 21.8$^\circ$~E to 33.8$^\circ$~E \\
Position filters & Largest distance from the median & $300 + 35\,\Delta t$ metres \\
 & Outliers: neighbours on either side; fewest needed & 5; 3 \\
 & Digit flips: neighbours on either side; fewest needed & 20; 6 \\
 & Digit flips: smallest digit compared & 0.01$^\circ$ \\
 & Longest gap interpolated & 10~s \\
Detection & Input size & 640$\times$640 pixels \\
 & Lowest confidence kept & 0.4 \\
 & Non-maximum suppression, IoU & 0.7 \\
Merging & Radius & 15~m \\
\bottomrule
\end{tabular}
\end{table}

\begin{table}[H]
\centering
\caption{Characters that the overlay parser accepts in place of the correct ones. The characters accepted for digits apply to positions, dates, times and speed, apart from ``/'', which is read as 7 in positions only.}
\label{tab:misread}
\footnotesize
\begin{tabular}{@{}p{0.3\textwidth}p{0.6\textwidth}@{}}
\toprule
Correct character & Also accepted \\
\midrule
S (south) & 5, \$, \S, 8 \\
E (east) & F, 3, \pounds, \texteuro, B \\
0 & O, o, Q, D \\
1 & l, I, i, T, t, \textbar \\
7 & / (positions only) \\
Decimal point & : \; , \; ; \; $\cdot$ \; ' \; - \; + \; \textasciitilde \; \% \; two of these together, or a space \\
Degrees outside Zambia & 3 and 8 exchanged, or 0 and 6 exchanged \\
\bottomrule
\end{tabular}
\end{table}

\bibliographystyle{ACM-Reference-Format}
\bibliography{paper-potholepaper26-dashcam_pothole_mapping-arxiv_v2}
\end{document}